%% file: preprint.tex
\documentclass[10pt,twocolumn,letterpaper]{article}

\usepackage[pagenumbers]{cvpr} % To force page numbers, e.g. for an arXiv version

\input{preamble}
\definecolor{cvprblue}{rgb}{0.21,0.49,0.74}
\usepackage[pagebackref,breaklinks,colorlinks,allcolors=cvprblue]{hyperref}

\def\confName{CVPR}
\def\confYear{2027}

\usepackage{hyperref}
\usepackage{url}

\usepackage{hyperref}
\usepackage{url}

\usepackage{amsmath}
\usepackage{booktabs}
\usepackage{enumitem}
\usepackage{hyperref}
\usepackage[capitalize, noabbrev]{cleveref}
\usepackage{subcaption}

\usepackage{algorithm}
\usepackage{algpseudocode}
\usepackage{pifont}        % \cmark / \xmark

\usepackage{graphicx}
\usepackage{amsmath}
\usepackage{cleveref}
\usepackage{multirow}
\usepackage{linguex}
\usepackage{sidecap}
\usepackage[utf8]{inputenc}
\usepackage[T1]{fontenc}

\usepackage{tabularx}

\usepackage{amssymb}
\usepackage{amsthm}

\usepackage{amsthm, amsmath, amssymb}
\newtheorem{proposition}{Proposition}

\usepackage[utf8]{inputenc} % allow utf-8 input
\usepackage[T1]{fontenc}    % use 8-bit T1 fonts
\usepackage{hyperref}       % hyperlinks
\usepackage{url}            % simple URL typesetting
\usepackage{booktabs}       % professional-quality tables
\usepackage{amsfonts}       % blackboard math symbols
\usepackage{nicefrac}       % compact symbols for 1/2, etc.
\usepackage{microtype}      % microtypography
\usepackage{xcolor}         % colors

\usepackage{svg}

\usepackage{wrapfig}
\usepackage[most]{tcolorbox}
\tcbuselibrary{breakable}
\definecolor{promptbg}{RGB}{245, 248, 250}
\definecolor{promptborder}{RGB}{76, 175, 147}
\definecolor{prompttitle}{RGB}{76, 175, 147}

\usepackage{amsmath,amssymb,amsthm}
\usepackage{algorithm,algpseudocode}
\usepackage{booktabs,tabularx,longtable,array,graphicx}
\usepackage[section]{placeins}
\usepackage{enumitem,needspace}
\newtheorem{corollary}[proposition]{Corollary}
\title{Q-Map Fusion: Recovering Shared World Models from Frozen Value Functions}

\author{
\textbf{Fangzhou Lin}$^{1,2,3,4}$\quad
\textbf{Shuo Xing}$^{1}$\quad
\textbf{Xin Li}$^{4}$\quad
\textbf{Wenbin He}$^{4}$\quad
\textbf{Zhengzhong Tu}$^{1}$\quad
\textbf{Liu Ren}$^{4}$\footnotemark[1]\\[4pt]
\footnotesize
$^{1}$ Texas A\&M University\;
$^{2}$ Worcester Polytechnic Institute\;
$^{3}$Tohoku University \\
\footnotesize
\footnotesize
$^{4}$Bosch Research North America \& Bosch Center for AI \;\\
\footnotesize
}

\begin{document}
\def\customfootnotetext#1#2{{%
  \let\thefootnote\relax
  \footnotetext[#1]{#2}}}

\maketitle

% \customfootnotetext{2}
% {\textsuperscript{$\dagger$}Project Advisors: Zhengzhong Tu and Xin Li}
\customfootnotetext{1}{\textsuperscript{*}Corresponding Author: Liu Ren}

\input{sec/0_abstract}    
\input{sec/1_intro}
\input{sec/2_relatedwork}
\input{sec/3_method}
\input{sec/4_exp}
\input{sec/5_con}
\clearpage
\newpage
{

\subsection*{LLM Usage Statement}

We used OpenAI Codex for language polishing of the manuscript and assistance with code debugging. The authors take full responsibility for all submitted content.

    \small
    \bibliographystyle{ieeenat_fullname}
    \bibliography{main}
}

% WARNING: do not forget to delete the supplementary pages from your submission 
\clearpage
\input{sec/X_suppl_1}
\input{sec/X_suppl_2}

\end{document}

%% file: sec/0_abstract.tex
\begin{abstract}
Value functions in reinforcement learning are tied to specific rewards and termination rules, yet tasks within the same environment share the underlying transition dynamics.
We study how value functions learned separately across tasks can be consolidated after training to support planning for new objectives.
Building on Bellman inversion, we treat frozen Q-functions as complementary linear measurements of the unknown transition law and propose \textbf{Q-Map Fusion} to jointly fit a single shared dynamics model.
Model recovery relies only on the source Q-functions and known task specifications, requiring no training trajectories, no updates to the source networks, and no additional environment interaction.
Once recovered, the shared model supports multi-step planning under unseen rewards, new safety or termination constraints, and shifted state coordinates.
For finite-state recovery, our theoretical analysis establishes two properties of multi-task value inversion.
First, accurate planning does not require uniquely identifying the full transition matrix: a one-step backup for a new task is controlled whenever its next-state value function is well approximated by the source Bellman measurements and a constant offset.
Second, because value estimation errors enter both current and successor states, redundant or nearly collinear tasks can amplify noise through large representation coefficients, whereas diverse tasks resolve transition ambiguities with better-conditioned representations.
Experiments across FourRooms (deterministic, windy, and nonlocal teleporting dynamics) and continuous control (MountainCar, Pendulum, and Reacher) show effective dynamics recovery and planning on held-out tasks.
Matched-budget and controlled perturbation studies further verify that task complementarity and robustness to value errors jointly govern the benefit of fusing additional Q-functions.
\end{abstract}

%% file: sec/1_intro.tex
\section{Introduction}
\label{sec:introduction}

\noindent\textbf{Consolidating task-specific values into shared dynamics.}
In reinforcement learning, a Q-function summarizes the expected long-term return of an action for a specific task \cite{harmon1996reinforcement,tan2017deep,chebotar2023q}.
By definition, it entangles the environment's transition dynamics with a particular reward function and termination rule \cite{saxe2013exact,candadai2020sources}.
When a downstream problem changes the goal, introduces new safety hazards that terminate an episode, or defines rewards over different state coordinates, previously trained policies and value functions cannot be applied directly.
At the same time, specialist agents trained for different tasks in the same domain implicitly capture different views of the same physical transition law \cite{chevalier2023minigrid,richens2025general}.
In many practical settings, retaining or sharing the raw interaction trajectories from every specialist is costly or infeasible, whereas the trained Q-networks themselves are compact and readily available.
We refer to a collection of such frozen, task-specific Q-functions as a \emph{Q bank}.
Our goal is to consolidate separately learned Q banks into a single shared transition model after training, without revisiting training trajectories or collecting new environment samples, so that the accumulated knowledge can support planning for new tasks.

\begin{figure*}[t]
    \centering
    \includegraphics[width=0.88\linewidth]{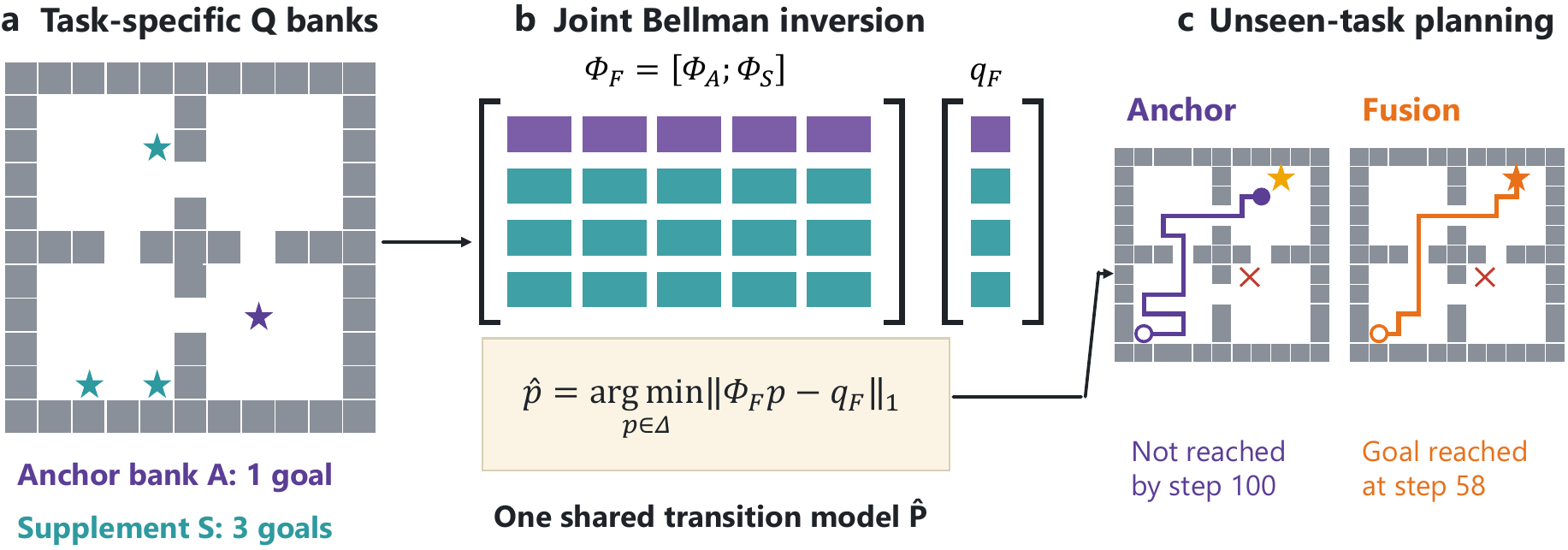}
    \vspace{-2mm}
    \caption{
    \textbf{Q-Map Fusion recovers a shared transition model from separately learned Q-functions.}
    (a) An anchor bank and a supplemental bank contain frozen Q-functions trained for different source goals in the same environment.
    (b) Each Q-function supplies a linear Bellman constraint on the unknown transition law. Stacking these constraints across banks jointly fits a shared dynamics model without accessing training trajectories.
    (c) The recovered model remains fixed and supports planning under new goals and newly introduced safety constraints.
    }
    \label{fig:qmap_overview}
    \vspace{-5mm}
\end{figure*}

\noindent\textbf{Resolving single-bank ambiguity via Bellman inversion.}
Existing methods that directly combine source value functions or policies, such as generalized policy improvement, do not recover an explicit transition model; as a result, they struggle when new tasks introduce state-dependent termination barriers or require multi-step detours that no source policy executes.
When task rewards and optimal Q-values are known, Bellman inversion offers a direct way to infer transition dynamics from value functions \cite{adamczyk2025inferring,letcher2026inverting}.
However, a single Q bank often leaves the dynamics needed for a new task underdetermined \cite{yu2019multi,rolland2022identifiability}.
At any state--action query, each Bellman equation constrains only a scalar expectation of the next-state value \cite{bellemare2017distributional,xie2021bellman,meyn2024projected}.
If two candidate next states yield identical Bellman backups under an existing anchor bank, shifting transition probability between them preserves all anchor Q-values while potentially reversing the optimal action under a new reward.

We resolve this ambiguity with \textbf{Q-Map Fusion} (\Cref{fig:qmap_overview}).
A supplemental task that assigns distinct backup values to those candidate successors provides an additional measurement direction that distinguishes between them.
Given aligned state and action spaces together with known reward and termination functions, Q-Map Fusion jointly fits one transition model to the Bellman residuals of multiple frozen Q banks.
In finite-state environments, we formulate recovery as rowwise $\ell_1$ minimization over the probability simplex or deterministic column matching.
In continuous state spaces, we fit a shared parametric successor network $f_\theta$ by backpropagating the joint Bellman residuals through the frozen Q-networks with respect to their state inputs.
In both settings, model fitting uses no trajectory buffers and no observed next-state labels.
Once fitted, the transition model is held fixed to plan for new rewards and termination rules via value iteration.

\noindent\textbf{Theoretical insights: subspace prediction and two-sided errors.}
Combining multiple imperfect Q banks raises two questions that do not appear in exact or single-task inversion.

First, how can a recovered model support reliable planning when the number of source tasks is still smaller than the number of candidate next states, leaving the full transition matrix unidentified?
For finite-state recovery with correctly specified supports and model classes, we prove a conditional prediction-error bound (\Cref{sec:prediction_control}) showing that full model identification is not required to control downstream backups \cite{farahmand2017value,grimm2020value}.
Specifically, we approximate a target function of the next state as a linear combination of the source tasks' Bellman measurements plus a constant offset.
The resulting error in its expected value under the recovered model is bounded by the approximation remainder, the optimization gap, and the effective Q-value errors scaled by the linear representation coefficients.
Consequently, even an underdetermined transition row yields accurate one-step predictions whenever the source measurements span the next-state variations relevant to the new task.

Second, how do estimation errors in learned Q-functions affect multi-bank fusion?
Unlike standard regression with noisy targets, approximate Q-functions introduce errors on both sides of the Bellman equation: both in the current state--action value being fitted and in the successor values that define the measurement matrix \cite{chebotar2023q}.
Our bound makes the resulting trade-off explicit.
Adding tasks with complementary value profiles reduces the unrepresented remainder while keeping the representation coefficients moderate.
By contrast, adding repeated or nearly collinear tasks provides little new constraint information while inflating the representation coefficients, which can amplify two-sided value errors.
Whether an additional Q bank improves planning therefore depends on both the transition ambiguities it resolves and the estimation error it introduces.

\noindent\textbf{Empirical evidence.}
We evaluate Q-Map Fusion across tabular FourRooms variants (deterministic, local windy, and nonlocal teleporting dynamics) \cite{fu2020d4rl} and continuous-state control domains (MountainCar, Pendulum, and a planar Reacher) \cite{brockman2016openai,towers2026gymnasium}.
In stochastic FourRooms, fusing supplemental goal banks reduces full-kernel transition MSE by $81.8\%$ in Windy ($4$ source tasks) and $93.2\%$ in Teleporting ($20$ source tasks over $68$ states), increasing normalized return on held-out tasks with new goals and unsafe terminal cells from $0.598$ and $0.740$ to $0.997$ and $1.000$.
In continuous control, jointly fitting a single dynamics network to two specialist Q banks (trained separately on disjoint pairs of goals) enables planning for tasks with speed limits, upright balance criteria, or joint-angle targets, matching or improving upon models recovered from a single agent trained on all four goals.
To isolate the factors predicted by our analysis, we conduct two controlled studies in Windy FourRooms:
at matched transition samples, Q-update budgets, and bank sizes, learning new source goals cuts transition MSE by $50.7\%$ and yields higher new-task return ($0.995$ vs.\ $0.913$) compared to relearning existing goals or training the original goals twice as long;
and under controlled two-sided Q-value perturbations, distinct source tasks retain near-optimal planning return ($0.990$ at noise standard deviation $0.1$) where nearly redundant tasks degrade ($0.675$).

\vspace{1mm}
\noindent We summarize our contributions as follows:
\begin{itemize}[nosep, leftmargin=*]
    \item We propose \emph{Q-Map Fusion} to recover a shared transition model from separately learned, frozen Q banks without accessing training trajectories or environment interactions, enabling multi-step planning under new rewards, safety constraints, and state coordinates.
    \item We derive a finite-state prediction-error bound under two-sided Q-value errors that relates one-step backup accuracy to how well source Bellman measurements represent a target next-state function, distinguishing task-relevant prediction control from full transition identification.
    \item We validate the framework across tabular and continuous-control benchmarks, using matched-budget acquisition controls and two-sided noise perturbation studies to show how task complementarity and error sensitivity govern model recovery and planning.
\end{itemize}

%% file: sec/2_relatedwork.tex
\section{Related Work}
\label{sec:related_work}

\noindent\textbf{Recovering dynamics from values.}
In reinforcement learning, Bellman inversion studies what environment information can be recovered from learned values \cite{malik2018efficient,zhao2022variants,hejna2023inverse,al2023ls,kadurha2025bellman,SuttonBarto2018Reinforcement,Mnih2013,schulman2017proximal}.
Adamczyk~\cite{adamczyk2025inferring} analyzes successor-state recovery in deterministic environments, including approximate values, and discusses resolving ambiguity by intersecting constraints from multiple cached value functions.
Letcher et al.~\cite{letcher2026inverting} develop $P$-learning, establish identifiability conditions for finite and continuous MDPs, analyze approximate Q-values, and demonstrate planning with extracted models on new tasks.
Q-Map Fusion builds directly on this inverse Bellman formulation.
% We examine how separately acquired Q banks contribute complementary constraints under estimation error, with controlled comparisons of task diversity and acquisition budget.

\noindent\textbf{Inverse learning of Markov Decision Process (MDP) components.}
Generalized inverse reinforcement learning infers uncertain rewards, transitions, and state or action spaces from observed policies that may be suboptimal~\cite{ramachandran2007bayesian,fu2017learning,li2020generalized,cao2021identifiability,dong2024towards,kelly2026unlearning}.
Inverse learning of MDP setting may supplies numerical Q-functions, known rewards and termination rules, and aligned state and action semantics \cite{ng2000algorithms,dvijotham2010inverse,herman2016inverse,cao2021identifiability}.
These inputs let us constrain a shared transition model through task-specific Bellman equations and reuse it for subsequent planning.

\noindent\textbf{Reusing values across tasks.}
The successor representation encodes expected discounted future state occupancy under a policy~\cite{Barreto2017,dayan1993improving,kulkarni2016deep,momennejad2017successor,fujimoto2021deep,Borsa2018}.
Successor features extend this decomposition to features; combined with generalized policy improvement, they support transfer by evaluating existing policies under a new reward and combining their action values~\cite{momennejad2017successor,szepesvari2022algorithms}.
Universal value function approximators share a value predictor across states and goals~\cite{zhong2013value,schaul2015universal}.
Value composition provides another route: Van Niekerk et al.~\cite{van2019composing,Lambert2020,Fellows2024} derive exact composition results for entropy-regularized tasks with deterministic dynamics and rewards differing on a common absorbing set.
These approaches reuse structure in value or policy representations.
% Our recovered object is an explicit transition model fitted to frozen scalar Q-functions and their task definitions; new-task decisions then follow from planning in that model.

\noindent\textbf{Models that preserve value predictions.}
Value-aware model learning measures dynamics errors through their effect on value functions~\cite{farahmand2017value,farahmand2018iterative,ayoub2020model,voelcker2022value}.
Value equivalence formalizes agreement of Bellman updates on selected policies and functions; for a fixed policy set, the function span determines which models remain indistinguishable~\cite{grimm2020value,grimm2021proper,klissarov2025discovering}.
Proper value equivalence further shows that preserving the values of all deterministic policies can suffice for optimal planning without uniquely identifying the dynamics~\cite{Schrittwieser2020,grimm2021proper,Freed2024}.
These results motivate distinguishing full dynamics recovery from useful prediction.
% Our finite-state analysis studies this distinction for joint Bellman fitting: errors in specified one-step predictions are bounded by the effective Q error and the coefficients expressing the prediction through the available constraints.

%% file: sec/3_method.tex
\section{Q-Map Fusion}
\label{sec:method}

Q-Map Fusion consolidates separately learned, frozen Q-functions into a shared transition model to support planning for new tasks.
We first formulate each source Q-function as a linear measurement of the unknown transition dynamics (\Cref{sec:shared_constraints}), then describe how we jointly fit a single transition model across multiple task banks in both finite and continuous state spaces (\Cref{sec:joint_recovery}).
Next, we establish our theoretical bound showing when underdetermined, noisy value measurements suffice to control downstream predictions (\Cref{sec:prediction_control}), and finally detail how the recovered model enables replanning under new rewards and termination rules (\Cref{sec:new_reward_planning}).

\subsection{Task values as measurements of shared dynamics}
\label{sec:shared_constraints}

\begin{figure}[t]
    \centering
    \includegraphics[width=0.8\linewidth]{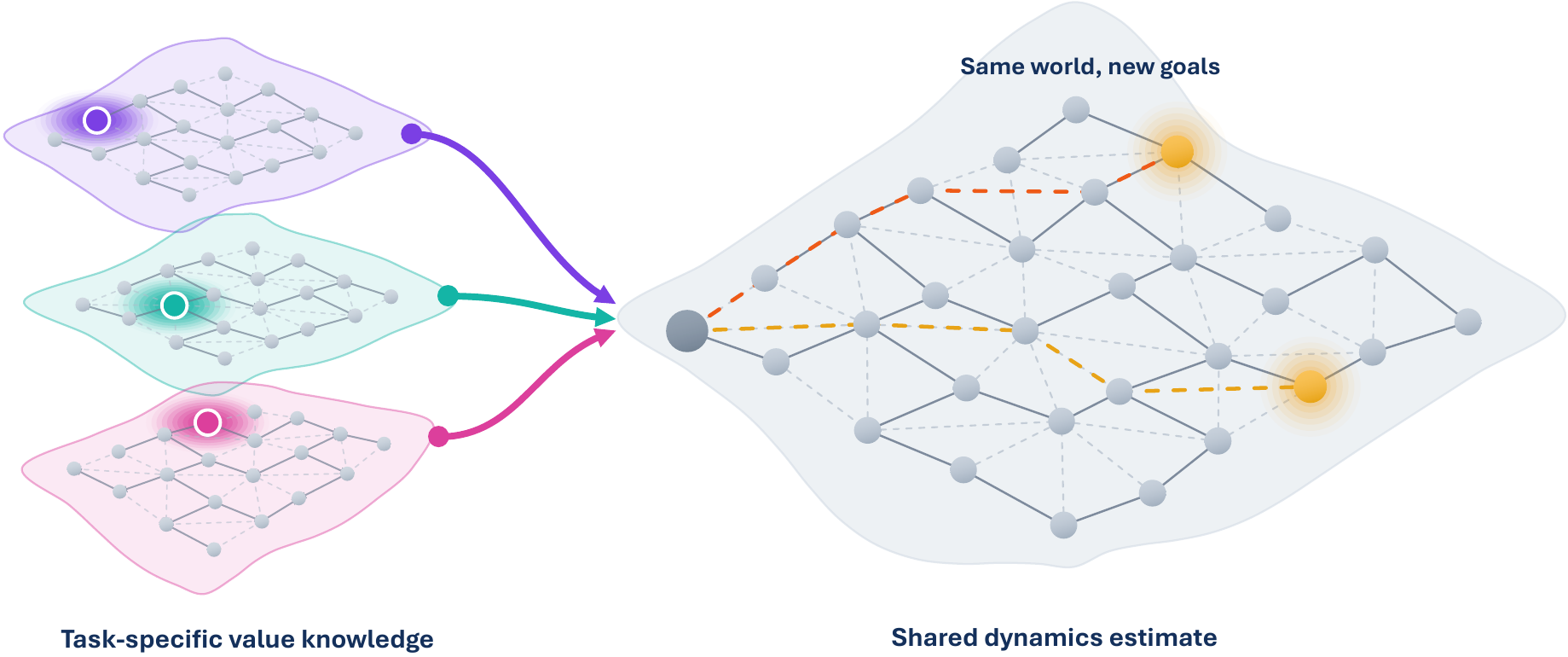}
    \caption{
    \textbf{New-task benefits from seen tasks.}
    Combining Bellman measurements from multiple source tasks narrows the compatible transition dynamics and improves planning for unseen objectives.
    }
    \label{fig:predictive-influence}
\end{figure}

Consider a family of tasks sharing aligned state and action spaces $\mathcal{S}, \mathcal{A}$, unknown transition dynamics $P^\star$, and discount factor $\gamma \in [0,1)$.
Pre-trained Q banks supply $K \ge 1$ indexed source records $\mathcal{B} = \{(\widehat{Q}_i, r_i, d_i)\}_{i=1}^K$, where each record consists of a frozen estimate $\widehat{Q}_i$ of the optimal Q-function, a known bounded arrival reward $r_i(s,a,s')$, and a termination indicator $d_i(s') \in \{0,1\}$.
Distinct value estimates learned for the same task are indexed as separate records in $\mathcal{B}$.
Upon arriving at next state $s'$, the agent receives reward $r_i(s,a,s')$, and continuation ceases whenever $d_i(s') = 1$.

For any state--action query $x = (s,a)$, let $Q_i^\star$ denote the exact optimal action-value function and $V_i^\star(s') = \sup_{a'\in\mathcal{A}} Q_i^\star(s',a')$ the corresponding state value.
Defining the exact one-step backup value at candidate successor $s'$ as $\phi_i^\star(x,s') = r_i(x,s') + \gamma(1-d_i(s'))V_i^\star(s')$, the Bellman optimality equation reads $Q_i^\star(x) = \mathbb{E}_{s'\sim P^\star(\cdot\mid x)}[\phi_i^\star(x,s')]$.
Replacing the exact values with the frozen estimates $\widehat{Q}_i$ and $\widehat{V}_i(s') = \sup_{a'\in\mathcal{A}}\widehat{Q}_i(s',a')$, Bellman inversion~\cite{adamczyk2025inferring,letcher2026inverting} defines the empirical backup value $\widehat{\phi}_i(x,s')$ and the Bellman residual $\delta_i(P;x)$ under a candidate transition model $P$:
\begin{equation}
\label{eq:bellman_probes}
\begin{aligned}
\widehat\phi_i(x,s')
&=r_i(x,s')+\gamma(1-d_i(s'))\widehat V_i(s'),\\
\delta_i(P;x)
&=\widehat Q_i(x)-
\mathbb E_{s'\sim P(\cdot\mid x)}[\widehat\phi_i(x,s')].
\end{aligned}
\end{equation}
Here $\widehat{\phi}_i(x,s')$ shares the same return units as $\widehat{Q}_i(x)$: it evaluates the return of task $i$ if query $x$ transitions deterministically to state $s'$.
At a fixed query $x$, the scalar $\widehat{Q}_i(x)$ and the next-state function $\widehat{\phi}_i(x,\cdot)$ are known quantities evaluated directly from the frozen bank, requiring no access to training trajectories.
With exact source values ($\widehat{Q}_i = Q_i^\star$), the true dynamics satisfy $\delta_i(P^\star;x) = 0$ for every record $i$.
Each source task thus provides a linear measurement constraining the expectation of $\widehat{\phi}_i(x,\cdot)$ under the unknown transition distribution $P^\star(\cdot\mid x)$ (Appendix~\ref{app:setup} details the formal Bellman conventions).

\subsection{Fitting one model to multiple banks}
\label{sec:joint_recovery}

A single source bank, which we call the \emph{anchor} bank, often leaves the transition distribution underdetermined~\cite{adamczyk2025inferring,letcher2026inverting}.
Specifically, if two candidate next states have identical backup values $\widehat{\phi}_i(x,s')$ for every record in the anchor bank, shifting transition probability mass between those two states leaves all anchor Bellman residuals unchanged.
Adding a \emph{supplemental} bank whose tasks assign distinct backup values to those candidate states breaks this symmetry and narrows the set of compatible transition laws (\Cref{fig:predictive-influence}).

\paragraph{Exact constraint intersection and an illustrative example.}
In a finite state space, let $\Omega_x = \{s'_1, \dots, s'_{m_x}\} \subseteq \mathcal{S}$ denote the ordered candidate successor set at query $x$.
We represent a transition row over $\Omega_x$ as a vector $p \in \mathcal{D}_x \subseteq \mathbb{R}^{m_x}$, where the prescribed row class $\mathcal{D}_x$ is either the probability simplex $\Delta_{m_x} = \{p \in \mathbb{R}_{\ge 0}^{m_x} : \mathbf{1}^\top p = 1\}$ for stochastic dynamics, or its vertex set of one-hot basis vectors $\{e_1, \dots, e_{m_x}\}$ (where $e_j$ places unit mass on $s'_j$) for deterministic dynamics.
To separate task information from estimation noise, let $\Phi_x \in \mathbb{R}^{K \times m_x}$ and $q_x \in \mathbb{R}^K$ denote the exact measurement matrix and target vector, with entries $\Phi_x[i,j] = \phi_i^\star(x,s'_j)$ and $q_x[i] = Q_i^\star(x)$.
For any subset of record indices $I \subseteq \{1,\dots,K\}$, the set of compatible transition rows is $\mathcal{C}_x(I) = \{p \in \mathcal{D}_x : \Phi_x[I,:]p = q_x[I]\}$.
Combining anchor indices $I_A$ and supplemental indices $I_S$ intersects their compatible sets:
\begin{equation}
\label{eq:compatible_intersection}
\mathcal C_x(I_A\cup I_S)
=\mathcal C_x(I_A)\cap\mathcal C_x(I_S).
\end{equation}
If the true row $p_x^\star$ belongs to $\mathcal{D}_x$, adding exact constraints retains $p_x^\star$ and shrinks the compatible set whenever a supplemental constraint excludes an anchor-compatible candidate, whereas repeating existing constraints leaves $\mathcal{C}_x$ unchanged.
Remaining unresolved perturbations $h$ must satisfy $\Phi_x h = 0$ and $\mathbf{1}^\top h = 0$ while maintaining feasibility in $\mathcal{D}_x$ (Appendix~\ref{app:exact_information} characterizes full simplex and deterministic identification).

To see how intersecting constraints resolves new-task decisions, consider a state $s$ with actions $\{a,b\}$ and three terminal candidate successors $\Omega_{(s,a)} = \Omega_{(s,b)} = \{z_1, z_2, z_3\}$ (Appendix~\ref{app:toy}).
Suppose the true transition rows over $(z_1, z_2, z_3)$ are $P^\star(\cdot\mid s,a) = (0.2, 0.3, 0.5)$ and $P^\star(\cdot\mid s,b) = (0.6, 0.4, 0)$.
Source task A rewards only $z_1$ ($Q_A^\star(s,a)=0.2, Q_A^\star(s,b)=0.6$), and source task B rewards only $z_2$ ($Q_B^\star(s,a)=0.3, Q_B^\star(s,b)=0.4$), making action $b$ optimal for both source tasks.
For a new task C that rewards only $z_3$, action $a$ is optimal ($Q_C^\star(s,a)=0.5 > Q_C^\star(s,b)=0$).
Task A alone cannot determine C's optimal action: the alternative rows $(0.2, 0.8, 0)$ and $(0.6, 0, 0.4)$ preserve all task-A values but make action $b$ appear optimal for C.
Task B alone fails similarly under the alternative rows $(0.7, 0.3, 0)$ and $(0, 0.4, 0.6)$.
Jointly enforcing task A, task B, and simplex normalization ($\mathbf{1}^\top p = 1$) uniquely recovers both transition rows and selects the optimal action $a$ for task C.

\paragraph{Joint finite-state recovery.}
Because learned Q-functions contain approximation errors, their Bellman equations may be mutually inconsistent.
Forming the empirical matrix $\widehat{\Phi}_x[i,j] = \widehat{\phi}_i(x,s'_j)$ and vector $\widehat{q}_x[i] = \widehat{Q}_i(x)$, we fit the transition row at query $x$ by minimizing the summed absolute Bellman residuals across all $K$ records:
\begin{equation}
\label{eq:joint_inversion}
L_x(p)=\|\widehat\Phi_xp-\widehat q_x\|_1,\qquad
p_x^{\rm opt}\in\arg\min_{p\in\mathcal D_x}L_x(p).
\end{equation}
Each column $j$ of $\widehat{\Phi}_x$ collects the $K$ task backup values at candidate successor $s'_j$.
For stochastic rows ($\mathcal{D}_x = \Delta_{m_x}$), Eq.~\eqref{eq:joint_inversion} is a linear program that selects a convex combination of columns; for deterministic rows ($\mathcal{D}_x = \{e_1, \dots, e_{m_x}\}$), it reduces to column matching, selecting the single column closest to $\widehat{q}_x$ in $\ell_1$ distance.
Once successor values $\widehat{V}_i(s')$ are cached, the state--action queries decouple and are solved independently to assemble the transition kernel $\widehat{P}$, assigning zero probability outside $\Omega_x$.
The objective sums raw residuals without bank-level reweighting: regrouping a fixed set of records into different banks leaves $L_x(p)$ unchanged, whereas repeating a subset of noisy records alters their relative weight (solver details are in Appendix~\ref{app:implementation}).

\paragraph{Continuous-state parametric realization.}
In continuous state spaces, we replace independent tabular rows with a shared deterministic successor network $f_\theta : \mathcal{S}\times\mathcal{A} \to \mathcal{S}$ that predicts the next state $s' = f_\theta(x)$.
Because a deterministic transition law places unit point mass at $f_\theta(x)$, the next-state expectation $\mathbb{E}_{s'\sim P(\cdot\mid x)}[\widehat{\phi}_i(x,s')]$ in Eq.~\eqref{eq:bellman_probes} reduces directly to point evaluation $\widehat{\phi}_i(x, f_\theta(x)) = r_i(x, f_\theta(x)) + \gamma(1-d_i(f_\theta(x)))\widehat{V}_i(f_\theta(x))$.
For a prescribed query distribution $\mu$ over $\mathcal{S}\times\mathcal{A}$ and fixed positive weights $w_i > 0$, we minimize the expected weighted $\ell_1$ residual:
\begin{equation}
\label{eq:parametric_inversion}
\mathcal L_\mu(\theta)
=\mathbb E_{x\sim\mu}\sum_{i=1}^K w_i
\left|\widehat Q_i(x)-\widehat\phi_i(x,f_\theta(x))\right|.
\end{equation}
Predicted successors must lie in the common domain where task rewards, termination indicators, and source Q-values are well defined.
During fitting, the source Q-networks remain frozen, and only the dynamics parameters $\theta$ are updated using input gradients of the frozen Q-functions and rewards with respect to the predicted state $f_\theta(x)$.
Because parameter sharing couples queries into a nonconvex optimization problem, our rowwise finite-state guarantees below do not automatically transfer to this parametric realization (Appendix~\ref{app:parametric_interface}).

\subsection{From fitted constraints to useful predictions}
\label{sec:prediction_control}

When the number of source records $K$ is smaller than the support size $m_x$, Eq.~\eqref{eq:joint_inversion} cannot uniquely identify every entry of the transition row $p_x^\star$.
Yet a transition model can support accurate downstream planning without identifying every individual transition probability, provided it accurately predicts the expectations of task-relevant functions of the next state~\cite{farahmand2017value,grimm2020value}.

For the finite-state estimator, assume support correctness ($\operatorname{supp} P^\star(\cdot\mid x) \subseteq \Omega_x$) and set $p_x^\star[j] = P^\star(s'_j\mid x)$.
With $V_i^\star(s) = \max_{a\in\mathcal{A}} Q_i^\star(s,a)$, let $\Delta Q_i = \widehat{Q}_i - Q_i^\star$ and $\Delta V_i = \widehat{V}_i - V_i^\star$ denote the source value estimation errors.
The effective Bellman error of the true row $p_x^\star$ under the learned measurements is $\varepsilon_x = \widehat{q}_x - \widehat{\Phi}_x p_x^\star$.
Subtracting the exact Bellman equation $q_x = \Phi_x p_x^\star$ gives
\begin{equation}
\label{eq:effective_value_error}
\varepsilon_x[i]
=\Delta Q_i(x)
-\gamma\mathbb E_{P^\star(\cdot\mid x)}
[(1-d_i(S'))\Delta V_i(S')].
\end{equation}
Equation~\eqref{eq:effective_value_error} holds without assuming independent or zero-mean value errors, and shows that estimation errors enter on both sides of the Bellman equation: in the current value $\Delta Q_i(x)$ and in the successor values $\Delta V_i(S')$ forming $\widehat{\Phi}_x$.

\begin{proposition}[Subspace prediction control]
\label{prop:prediction_control}
\label{app:prop:prediction}
Assume $p_x^\star, \widehat{p}_x \in \mathcal{D}_x \subseteq \Delta_{m_x}$ and $L_x(\widehat{p}_x) \le \min_{p\in\mathcal{D}_x} L_x(p) + \tau_x$ with optimization gap $\tau_x \ge 0$.
For any specified next-state function $\psi \in \mathbb{R}^{m_x}$ and any linear representation $\psi^\top = c^\top \widehat{\Phi}_x + \beta \mathbf{1}^\top + \eta_x^\top$ with coefficients $c \in \mathbb{R}^K$, constant offset $\beta \in \mathbb{R}$, and remainder $\eta_x \in \mathbb{R}^{m_x}$, the prediction discrepancy satisfies
\begin{equation}
\label{eq:task_prediction}
\left|\psi^\top(\widehat p_x-p_x^\star)\right|
\le\|c\|_\infty\bigl(2\|\varepsilon_x\|_1+\tau_x\bigr)
+2\|\eta_x\|_\infty.
\end{equation}
\end{proposition}

Appendix~\ref{app:error_analysis} provides the proof.
Near-optimal fitting controls the discrepancy along the measured directions $\widehat{\Phi}_x(\widehat{p}_x - p_x^\star)$, simplex normalization cancels the constant component $\beta\mathbf{1}^\top$, and the $\ell_1$ diameter of the simplex bounds the unrepresented remainder $\eta_x$.

Proposition~\ref{prop:prediction_control} highlights three properties governing multi-bank recovery:
\begin{enumerate}[nosep, leftmargin=*]
    \item \emph{Subspace prediction without full identification:} When source values and optimization are exact ($\varepsilon_x = 0, \tau_x = 0$), any next-state function $\psi$ that lies in the affine span of the rows of $\widehat{\Phi}_x$ and $\mathbf{1}^\top$ ($\eta_x = 0$) incurs zero expectation error ($\psi^\top \widehat{p}_x = \psi^\top p_x^\star$), even if the transition row $p_x^\star$ is not uniquely identified.
    \item \emph{Task complementarity vs.\ error amplification:} Different choices of $(c,\beta)$ trade the representation remainder $\|\eta_x\|_\infty$ against the error-amplification factor $\|c\|_\infty$. Fusing diverse tasks with complementary value profiles shrinks $\|\eta_x\|_\infty$ while keeping $\|c\|_\infty$ moderate. Conversely, adding repeated or nearly collinear tasks fails to span new directions and can require large coefficients $\|c\|_\infty$ that amplify the two-sided error $\|\varepsilon_x\|_1$ (Appendix~\ref{app:biased_example} gives an analytical example where biased redundant tasks worsen recovery).
    \item \emph{Downstream one-step backup control:} For a new task $(r_{\rm new}, d_{\rm new})$ and a candidate value function $V$, choosing $\psi_{V,x}[j] = r_{\rm new}(s,a,s'_j) + \gamma(1-d_{\rm new}(s'_j))V(s'_j)$ in Eq.~\eqref{eq:task_prediction} directly bounds the one-step Bellman backup error at query $x$. Stronger uniform recovery conditions and full policy-regret bounds are detailed in Appendices~\ref{app:error_analysis} and~\ref{app:planning}.
\end{enumerate}

\subsection{Replanning beyond the source tasks}
\label{sec:new_reward_planning}

Holding the recovered transition model $\widehat{P}$ fixed, any new bounded reward $r_{\rm new}$ and termination indicator $d_{\rm new}$ define the downstream backup $b_V^{\widehat{P}}$ and Bellman optimality operator $\mathcal{T}_{\rm new}^{\widehat{P}}$:
\begin{equation}
\label{eq:new_task_backup}
\begin{aligned}
b_V^{\widehat P}(s,a)
&=\mathbb E_{s'\sim\widehat P(\cdot\mid s,a)}
\bigl[r_{\rm new}(s,a,s')\\
+\gamma(1-d_{\rm new}(s'))V(s')\bigr],\\
(\mathcal T_{\rm new}^{\widehat P}V)(s)
&=\sup_{a\in\mathcal A}b_V^{\widehat P}(s,a).
\end{aligned}
\end{equation}
The new task enters exclusively through Eq.~\eqref{eq:new_task_backup}, requiring no source Q-function for $(r_{\rm new}, d_{\rm new})$ and accommodating new state-dependent safety or termination rules.

In finite state and action spaces, $\mathcal{T}_{\rm new}^{\widehat{P}}$ is a $\gamma$-contraction in the supremum norm.
Algorithm~\ref{alg:q_map_fusion} accepts the final value iterate $V_t$ once successive differences fall below $\epsilon_V$ and recomputes the action backups $b_{V_t}^{\widehat{P}}$ before extracting the greedy policy $\widehat{\pi}$ (full procedure and stopping bounds are in Appendix~\ref{app:implementation}).
In the continuous-state parametric realization, $\widehat{P}$ places unit mass at $f_{\widehat{\theta}}(s,a)$, reducing the expectation in Eq.~\eqref{eq:new_task_backup} to evaluation at that predicted successor while using grid-based value interpolation and discrete action maximization.

\begin{algorithm}[t]
\caption{Finite-state Q-Map Fusion}
\label{alg:q_map_fusion}
\begin{algorithmic}[1]
\Require Finite $\mathcal S,\mathcal A$; frozen records $\mathcal B$;
$\gamma\in[0,1)$; supports $\{\Omega_x\}$; row classes $\{\mathcal D_x\}$
\Require New task $(r_{\rm new},d_{\rm new})$; $\epsilon_V>0$;
solver checks and tie rules (Appendix~\ref{app:implementation})
\Ensure Recovered kernel $\widehat P$ and policy $\widehat\pi$, or failure
\State Form $(\widehat\Phi_x,\widehat q_x)$ for every $x=(s,a)$
using Equation~\eqref{eq:bellman_probes}.
\State Fit Equation~\eqref{eq:joint_inversion} rowwise by
simplex LP or deterministic column matching.
\State \Return failure if a solver fails or a row fails the declared probability checks.
\State Assemble $\widehat P$ from the fitted rows, assigning zero mass outside $\Omega_x$.
\State Set $V_0\gets0$.
\State Compute $V_t\gets\mathcal T_{\rm new}^{\widehat P}V_{t-1}$,
$t=1,2,\ldots$, accepting the first $V_t$ with
$\|V_t-V_{t-1}\|_\infty\le\epsilon_V$.
\State Recompute $b_{V_t}^{\widehat P}$ and choose
$\widehat\pi(s)\in\arg\max_a b_{V_t}^{\widehat P}(s,a)$ using the fixed tie rule.
\State \Return $(\widehat P,\widehat\pi)$.
\end{algorithmic}
\end{algorithm}

%% file: sec/4_exp.tex
\section{Experiments}
\label{sec:experiments}

We evaluate Q-Map Fusion around four questions that test our methodological and theoretical claims:
(1) Can fusing supplemental Q banks resolve transition ambiguities and enable safe planning under new goals and terminal hazards, even when the transition matrix is globally underdetermined (\Cref{sec:exp_v8_fourrooms})?
(2) In continuous state spaces, can a single parametric dynamics network consolidate separately trained specialist Q-networks to solve tasks with new speed constraints and shifted state coordinates (\Cref{sec:exp_v8_continuous})?
(3) At matched environment samples and Q-update budgets, does improved planning stem from task diversity rather than larger training budgets or more Q-functions (\Cref{sec:exp_v8_resources})?
(4) Under two-sided Q-value errors, do complementary tasks resist the noise amplification that destabilizes nearly collinear tasks, as predicted by Proposition~\ref{prop:prediction_control} (\Cref{sec:exp_v8_noise})?

\noindent\textbf{Evaluation protocol.}
Across all experiments, source Q-functions remain frozen during model recovery, and the recovered transition model remains fixed when planning for downstream test tasks via value iteration.
Model recovery queries only the frozen Q-functions and known source task definitions without next-state supervision.
We evaluate planned policies in the true environment using \emph{normalized return}, where $1.0$ matches a reference policy planned with the true dynamics on the same setup (unclipped; ratios can exceed $1.0$ in continuous spaces where the reference planner uses finite-grid approximation).
In FourRooms, we also report full-kernel \emph{transition MSE} over all state--action--successor triples, averaging test tasks within each fitted model before averaging across trials (Appendix~\ref{expapp:v8_protocols}).

\subsection{Model recovery and replanning in FourRooms}
\label{sec:exp_v8_fourrooms}

\begin{table}[t]
    \centering
    \small
    \setlength{\tabcolsep}{4pt}
    \caption{\textbf{Additional source tasks improve stochastic FourRooms models.}
    Three trials per dynamics variant, with two test tasks per model.
    Q counts give Anchor/Fusion source records; MSE is in units of $10^{-3}$.}
    \label{tab:exp_v8_fourrooms}
    \begin{tabular*}{\linewidth}{@{\extracolsep{\fill}}lcrrrr@{}}
    \toprule
    & Q counts & \multicolumn{2}{c}{MSE ($\times 10^{-3}$) $\downarrow$}
    & \multicolumn{2}{c}{New-task return $\uparrow$}\\
    \cmidrule(lr){3-4}\cmidrule(l){5-6}
    Dynamics & A/F & Anchor & Fusion & Anchor & Fusion\\
    \midrule
    Deterministic & $1/3$ & 0 & 0 & 1.0000 & 1.0000\\
    Windy & $1/4$ & 5.6345 & \textbf{1.0255} & 0.5978 & \textbf{0.9970}\\
    Teleporting & $5/20$ & 9.4949 & \textbf{0.6436} & 0.7398 & \textbf{0.9999}\\
    \bottomrule
    \end{tabular*}
\end{table}

\begin{figure}[h]
    \centering
    \begin{subfigure}[t]{0.48\linewidth}
        \centering
        \includegraphics[width=\linewidth]{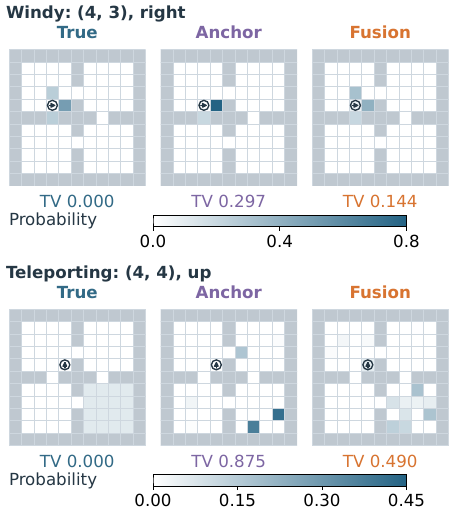}
        \caption{Recovered distributions.}
        \label{fig:exp_v10_transition_rows}
    \end{subfigure}\hfill
    \begin{subfigure}[t]{0.48\linewidth}
        \centering
        \includegraphics[width=\linewidth]{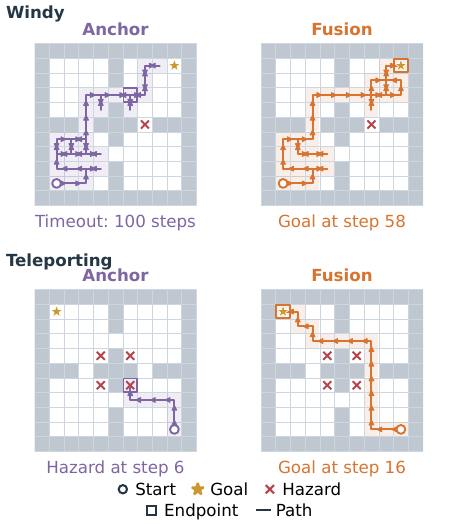}
        \caption{True environment plans.}
        \label{fig:exp_v10_spatial_behavior}
    \end{subfigure}
    \caption{\textbf{From recovered transitions to new-task behavior.}
    \textbf{(a)} Successor distributions at one query per environment; TV denotes per-query total variation error.
    \textbf{(b)} Paired rollouts under shared initial states and random streams (shown up to $100$ of $200$ evaluation steps).}
    \label{fig:exp_v11_fourrooms}
\end{figure}

FourRooms has $68$ accessible cells in an $11\times11$ grid divided into four rooms connected by narrow doors, with four cardinal actions (wall collisions leave the agent in place).
We test three dynamics variants: \emph{Deterministic} executes the requested move; \emph{Windy} moves in the requested direction with probability $0.5$ and either orthogonal direction with probability $0.25$ (candidate support $m_x \le 5$); and \emph{Teleporting} jumps uniformly to the $16$ interior cells of the diagonally opposite room when departing from designated cells ($m_x = 68$).
Source tasks correspond to different goal cells, with fixed background rewards added in Deterministic to distinguish non-goal transitions.
We compare an \emph{Anchor} model ($K=1$ single-task Bellman inversion~\cite{adamczyk2025inferring,letcher2026inverting} in Deterministic and Windy; $K=5$ in Teleporting) against a \emph{Fusion} model incorporating supplemental goals ($K=3, 4,$ and $20$).
Two held-out test tasks require reaching unseen goals while avoiding newly introduced \emph{unsafe cells} that terminate the episode with zero reward (Appendix~\ref{expapp:v8_fourrooms_protocol}).

\Cref{tab:exp_v8_fourrooms} shows that Fusion raises mean normalized return from $0.5978$ to $0.9970$ in Windy and from $0.7398$ to $0.9999$ in Teleporting, while reducing full-kernel transition MSE by $81.80\%$ and $93.22\%$ (improving all six stochastic model pairs, while Deterministic is already solved at $K=1$).
Notably, in Teleporting, $K=20$ source tasks are far fewer than the $m_x=68$ candidate successors, confirming Proposition~\ref{prop:prediction_control} that accurate downstream planning does not require full rank identification.

\noindent\textbf{Recovered transitions and executed plans.}
\Cref{fig:exp_v11_fourrooms} connects transition recovery to planned behavior.
At representative queries (\Cref{fig:exp_v10_transition_rows}), Fusion accurately recovers both local Windy dispersion and nonlocal Teleporting transitions (reducing state-averaged TV from $0.480$ to $0.162$ in Windy and from $0.379$ to $0.082$ in Teleporting).
When executed under the true dynamics (\Cref{fig:exp_v10_spatial_behavior}), Fusion reaches the Windy goal at step $58$ whereas Anchor fails within $100$ steps; in Teleporting, Anchor terminates on an unsafe cell at step $6$, whereas Fusion detours safely to reach the goal at step $16$.
Across all valid nonterminal initial states under paired random streams, Fusion reaches the goal from $66/66$ Windy starts and $63/63$ Teleporting starts, compared with $25/66$ and $27/63$ for Anchor.
Incremental prefix evaluations ($K=5,10,15,20$ in Teleporting; Appendix~\ref{expapp:v10_spatial_diagnostics}) further reveal that expanding from $5$ to $10$ tasks lowers mean TV ($0.379$ to $0.106$) without improving return ($0.444$ to $0.364$), whereas $15$ and $20$ tasks resolve the key transition ambiguities along the safe detour to achieve $1.000$ return.

\subsection{Planning for new tasks in continuous environments}
\label{sec:exp_v8_continuous}

\begin{table}[h]
    \centering
    \small
    \setlength{\tabcolsep}{5pt}
    \caption{\textbf{Planning with models recovered from frozen agents.}
    Mean normalized return over three model fits and all three test tasks per environment, conditional on fixed source agents.}
    \label{tab:exp_v8_continuous}
    \begin{tabular*}{\linewidth}{@{\extracolsep{\fill}}lccc@{}}
    \toprule
    Environment & Single-agent model & Two-bank model & Diff.\\
    \midrule
    MountainCar & 0.9349 & \textbf{0.9765} & +0.0416\\
    Pendulum    & 0.9998 & \textbf{1.0004} & +0.0006\\
    Reacher     & 1.0141 & \textbf{1.0395} & +0.0254\\
    \bottomrule
    \end{tabular*}
\end{table}

\begin{figure}[h]
    \centering
    \includegraphics[width=0.82\linewidth]{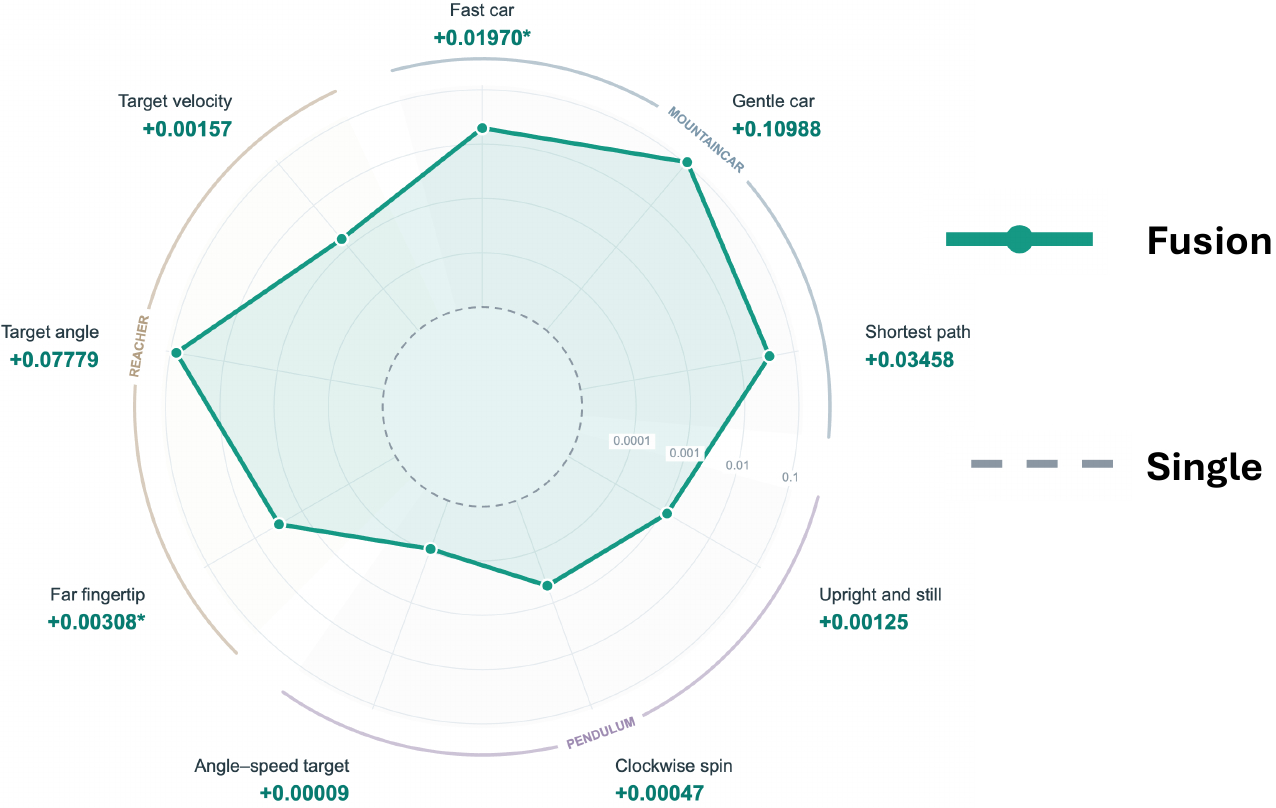}
    \caption{\textbf{Task-level return differences (Two-bank minus Single-agent).}
    Dots show individual world-model fits; diamonds show task means.}
    \label{fig:exp_v11_tasks}
\end{figure}

We next evaluate three continuous-state, discrete-action environments using the parametric realization in Eq.~\eqref{eq:parametric_inversion} under sparse first-arrival rewards, each defining four source goals and three held-out test tasks (Appendix~\ref{expapp:v8_continuous_evaluation}).
In \textbf{MountainCar} (position, velocity; $3$ thrust actions), source goals specify positions, while test tasks require a target velocity (\emph{Fast car}), hilltop arrival under a strict speed limit that terminates without reward if $|v| > 0.05$ (\emph{Gentle car}), or arrival at either of two positions (\emph{Shortest path}).
In \textbf{Pendulum} (angle, angular velocity; $3$ torques), source goals depend only on angle, while test tasks require low-speed upright arrival, target spin velocity, or an angle--velocity pair.
In \textbf{Reacher} (a planar two-link arm with $2$ link angles, $2$ angular velocities, and $9$ torque actions), source goals specify fingertip $(x,y)$ positions, while test tasks target a farther fingertip location (\emph{Far fingertip}), a joint-angle pair (\emph{Target angle}), or an angular-velocity pair.

\noindent\textbf{Fitting and planning with consolidated specialist banks.}
We compare a \emph{Single-agent model}, recovered from one agent trained on all four source goals ($20$M steps), with a \emph{Two-bank model}, jointly recovered from two specialists trained separately on disjoint pairs of two goals each ($20$M steps per specialist; equal budgets are tested in \Cref{sec:exp_v8_resources}).
Both cover the same four source goals and share the residual network $f_\theta$, equal goal weights ($w_i = 1/4$), planning grids, and evaluation starts.
During fitting, only $\theta$ is updated via gradients of Eq.~\eqref{eq:parametric_inversion} through the state inputs of the frozen Q-networks (in Reacher, $f_\theta$ predicts 4D joint angles and velocities and applies forward kinematics to query the fingertip-conditioned source Q-networks), after which grid value iteration plans for each new task (Appendix~\ref{expapp:v8_continuous_fit}).

\begin{figure}[h]
    \centering
    \includegraphics[width=\linewidth]{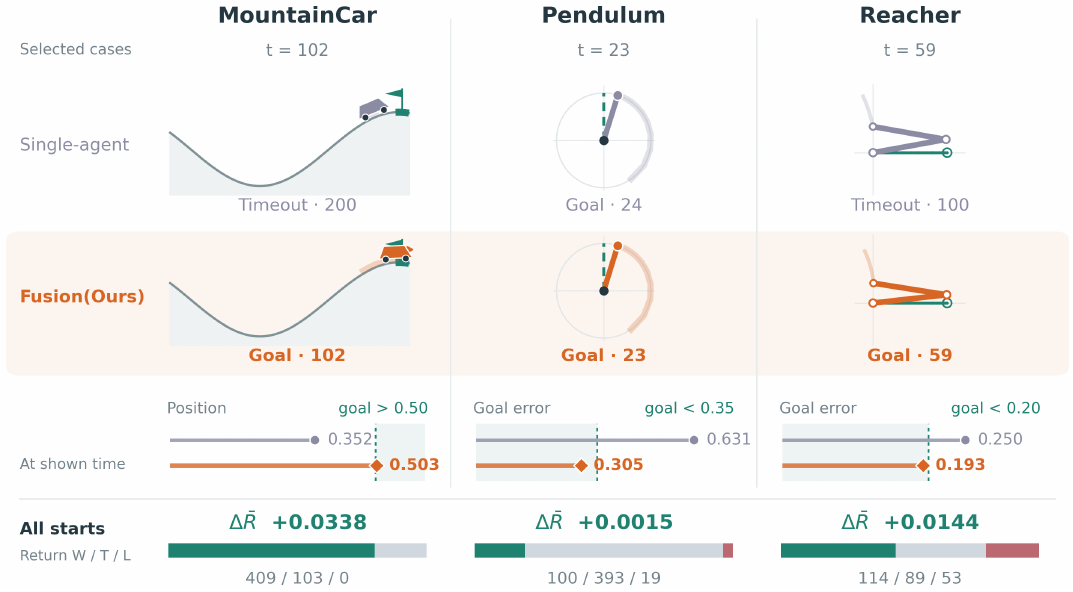}
    \caption{\textbf{Model fusion can turn missed goals into arrivals and reach goals earlier.}
    Paired rollouts from identical initial states are shown at the Two-bank (Ours) policy's first goal arrival, alongside full-cohort return outcome distributions across all initial states.}
    \label{fig:exp_v13_continuous_benefits}
\end{figure}

\Cref{tab:exp_v8_continuous} and \Cref{fig:exp_v11_tasks} show that the two-bank model increases mean normalized return across all three environments, led by \emph{Gentle car} ($+0.1099$) and \emph{Shortest path} ($+0.0346$) in MountainCar and \emph{Target angle} ($+0.0778$) in Reacher, while \emph{Fast car} ($-0.0197$) and \emph{Far fingertip} ($-0.0031$) are slightly lower and Pendulum stays near $1.0$ (evaluated over three world-model seeds on competent source agents; all $27$ task cells are in Appendix~\ref{expapp:v8_continuous}).

\noindent\textbf{How fusion improves task execution.}
Paired simulator replays in \Cref{fig:exp_v13_continuous_benefits} link these gains to concrete behavior: in MountainCar \emph{Gentle car}, the two-bank policy regulates speed to reach the hilltop at step $102$ without violating the velocity bound while the single-agent policy times out at step $200$; in Reacher \emph{Target angle}, it reaches the target angles at step $59$ versus a $100$-step timeout; and in Pendulum, it enters the low-speed upright region at step $23$ rather than step $24$.
Across all evaluation starts, the two-bank model achieves $100\%$ goal arrival ($512/512$ vs.\ $507/512$, eliminating $1$ speed violation and $4$ timeouts) with $409$ return wins, $103$ ties, and $0$ losses in \emph{Gentle car}; $100$ earlier-arrival wins vs.\ $19$ losses ($393$ ties) in Pendulum; and $114$ wins vs.\ $53$ losses ($89$ ties, lifting total goal arrivals from $203$ to $208$ of $256$ starts) in Reacher (Appendices~\ref{expapp:v12_continuous_replays} and~\ref{expapp:v13_gain_examples}).

\subsection{Benefits of fusing different source tasks}
\label{sec:exp_v8_resources}

To isolate task diversity from sample budget and bank size, we run a matched-budget study in Windy FourRooms across six paired trials (Appendix~\ref{expapp:v8_resources}).
Starting from an \emph{Original bank} trained on two goals $\{g_1, g_2\}$, \emph{Fuse same tasks} adds an independent bank for $\{g_1, g_2\}$, whereas \emph{Fuse different tasks} adds a bank for two new goals $\{g_3, g_4\}$.
Both fusion conditions use $K=4$ Q-functions and match total transition draws ($10.88$M) and scalar Q updates ($21.76$M), twice the budget of the original bank.
Fusing different tasks reduces mean transition MSE by $50.7\%$ compared with fusing the same tasks ($1.181\times10^{-3}$ vs.\ $2.395\times10^{-3}$, improving all six paired trials; Appendix \Cref{fig:expapp_v8_all_controls}).
Directly echoing Proposition~\ref{prop:prediction_control}, this improved subspace coverage cuts the mean one-step Bellman backup discrepancy $E_{\rm backup}$ on the held-out tasks by $46.9\%$ ($2.741\times10^{-3}$ vs.\ $5.162\times10^{-3}$) and raises normalized planning return from $0.9128$ to $0.9950$ (improving five of six trials).

Across all three evaluated budgets ($0.544$M, $2.720$M, and $10.880$M transition draws; Appendix \Cref{fig:exp_v9_budget_scaling} and \Cref{expapp:v8_resource_means}), \emph{Fuse different tasks} consistently achieves lower transition MSE, lower one-step backup error, and higher new-task return than both \emph{Fuse same tasks} and \emph{Longer training}, which trains the original two goals $\{g_1, g_2\}$ for twice as many sweeps ($0.8971$ return and $4.237\times10^{-3}$ backup error at the largest budget).
Moreover, relative to a centralized multi-task baseline that trains all four goals simultaneously on shared draws ($0.9984$ return and $0.885\times10^{-3}$ MSE), post-hoc fusion of separately learned banks recovers $99.7\%$ of the centralized planning return ($0.9950$).

\subsection{Fusion with inaccurate Q-values}
\label{sec:exp_v8_noise}

Finally, we test whether task diversity resists two-sided Q-value errors, as predicted by Eq.~\eqref{eq:effective_value_error} and Proposition~\ref{prop:prediction_control} (Appendix~\ref{expapp:v8_noise}).
Using continuing tasks with dense arrival rewards (unit supremum norm) in Windy FourRooms, we compare three groups of $K=4$ Q-functions across six paired realizations: \emph{Repeated tasks} (one shared reward map), \emph{Similar tasks} (small perturbations of a common map, yielding nearly collinear Bellman rows), and \emph{Different tasks} (four independent reward maps).
We compute exact optimal Q tables and add entrywise Gaussian noise with standard deviation $\in \{0, 0.001, 0.01, 0.1\}$ to both current values $\widehat{Q}_i(x)$ and successor values $\widehat{V}_i(s')$.
Without noise, both \emph{Similar} and \emph{Different} tasks span the local support ($m_x \le 5$), recovering the transition kernel to numerical precision with return $1.000$ (whereas \emph{Repeated} reaches $0.492$).

Under perturbations, independent noise makes even the \emph{Repeated} measurement matrices numerically full rank, yet their one-step backup error ($11.53\times10^{-3}$ at noise $0.1$) and return ($0.5206$) remain poor, confirming that noisy algebraic rank alone does not yield useful constraints.
As noise increases (Appendix  \Cref{expapp:v8_noise_means}), \emph{Similar} tasks also degrade rapidly because their nearly collinear rows require large coefficients $\|c\|_\infty$ in Proposition~\ref{prop:prediction_control} that amplify the two-sided error $\|\varepsilon_x\|_1$, causing one-step backup error to surge from $0.608\times10^{-3}$ (at noise $0.001$) to $9.611\times10^{-3}$ (at noise $0.1$).
In contrast, \emph{Different} tasks provide well-conditioned measurement directions, retaining $0.9901$ return versus $0.6754$ for \emph{Similar} tasks at noise $0.1$, with $86.6\%$ lower transition MSE ($0.564\times10^{-3}$ vs.\ $4.202\times10^{-3}$) and $75.4\%$ lower one-step backup error ($2.366\times10^{-3}$ vs.\ $9.611\times10^{-3}$).

%% file: sec/5_con.tex
\section{Conclusion}
\label{sec:conclusion}

We presented Q-Map Fusion, a framework that consolidates separately learned, frozen Q-functions into a shared transition model via Bellman inversion, requiring no training trajectories and no additional environment interaction.
Our theoretical analysis and experiments across finite-state and continuous-control domains show that accurate planning under new rewards and termination rules does not require identifying the full transition matrix, provided the source Bellman measurements span the task-relevant next-state variations.
Matched-budget and perturbation studies further confirm that complementary tasks resist the two-sided value-error amplification that destabilizes redundant measurements.
We hope this perspective encourages reusing task-specific value functions as compact sources of shared environment knowledge for decisions beyond their original objectives.

%% file: sec/X_suppl_1.tex
\numberwithin{equation}{section}

\section{Problem specification and Bellman construction}
\label{app:setup}

This appendix provides the formal definitions, proofs, and solver specifications supporting Section~\ref{sec:method}.
The Bellman inversion formulation and its constrained solvers build on Letcher et al.~\cite{letcher2026inverting}, extended here to analyze multi-bank consolidation under the joint estimator in Equation~\eqref{eq:joint_inversion}.
Sections~\ref{app:setup} and~\ref{app:exact_information} formalize the measurement construction and its exact identifiability conditions.
Section~\ref{app:error_analysis} proves the residual and subspace prediction bounds in the main text, and Section~\ref{app:planning} links uniform transition accuracy to downstream planning performance.
Sections~\ref{app:implementation} and~\ref{app:protocols} detail the numerical solvers and experimental protocols.

\subsection{Tasks, queries, and termination}

Let $\mathcal{S}$ and $\mathcal{A}$ be finite, nonempty sets, $P^\star(\cdot\mid s,a)$ be the true transition distribution, and $0 \le \gamma < 1$.
Each source task record $i \in \{1,\dots,K\}$ has a known bounded arrival reward $r_i:\mathcal{S}\times\mathcal{A}\times\mathcal{S}\to\mathbb{R}$ and a termination indicator $d_i:\mathcal{S}\to\{0,1\}$.
Define the continuation indicator $D_i = 1 - d_i$ and the Bellman optimality operator
\begin{equation}
\label{app:eq:q_operator}
(\mathcal F_i Q)(s,a)=
\sum_{s'}P^\star(s'\mid s,a)
\left[r_i(s,a,s')+\gamma D_i(s')\max_{a'}Q(s',a')\right].
\end{equation}
Because arrival reward is collected before termination suppresses subsequent continuation, and the maximum operator is nonexpansive in the supremum norm, we have $\|\mathcal{F}_i Q - \mathcal{F}_i W\|_\infty \le \gamma\|Q - W\|_\infty$.
Thus $\mathcal{F}_i$ admits a unique fixed point $Q_i^\star$, with state value $V_i^\star(s) = \max_{a} Q_i^\star(s,a)$.

Equation~\eqref{app:eq:q_operator} defines action values at every state--action query $(s,a)$, including queries whose current state satisfies $d_i(s)=1$, because termination is evaluated upon arriving at the successor $s'$.
Accordingly, $Q_i^\star(s,a)$ is not forced to zero solely because $d_i(s)=1$.
The supplied frozen maps $\widehat{Q}_i$ are queried directly as stored, and our analysis measures their deviation from $Q_i^\star$.
All $K$ task records share aligned state and action indexing.
Constructing the Bellman measurements requires $\widehat{Q}_i(s,a)$ at the queried pair and the action values needed to evaluate $\widehat{V}_i(s')$ at candidate nonterminal successors; at terminal successors where $d_i(s')=1$, the continuation term vanishes.

\subsection{From Bellman equations to task rows}

Fix a query $x=(s,a)$ and a nonempty ordered candidate successor set $\Omega_x = \{s'_1,\ldots,s'_{m_x}\} \subseteq \mathcal{S}$.
When $\operatorname{supp}P^\star(\cdot\mid x) \subseteq \Omega_x$, define the true transition vector $p_x^\star[j] = P^\star(s'_j\mid x)$.
For exact source values, the measurement matrix and target vector are
\begin{equation}
\label{app:eq:exact_rows}
\Phi_x[i,j]=r_i(x,s'_j)+\gamma D_i(s'_j)V_i^\star(s'_j),
\qquad q_x[i]=Q_i^\star(s,a).
\end{equation}
Expanding Equation~\eqref{app:eq:q_operator} over $\Omega_x$ yields the linear system $\Phi_x p_x^\star = q_x$.
Replacing $Q_i^\star$ and $V_i^\star$ with the frozen estimates $\widehat{Q}_i$ and $\widehat{V}_i$ produces the empirical matrix $\widehat{\Phi}_x$ and vector $\widehat{q}_x$ in Section~\ref{sec:joint_recovery} via Equation~\eqref{eq:bellman_probes}.
The prescribed row class $\mathcal{D}_x$ is either the probability simplex $\Delta_{m_x}$ or its vertex set $\{e_1,\ldots,e_{m_x}\}$.
The feasibility condition $p_x^\star \in \mathcal{D}_x$ encompasses both support correctness and model-class correctness; misspecified supports and model classes are analyzed in Section~\ref{app:support_error}.

In our finite-state experiments, source rewards specialize to arrival-state rewards $r_i(s')$.
Under either $r_i(s,a,s')$ or $r_i(s')$, each task row is linear in the unknown transition probabilities.
If a bank instead supplies policy-evaluation critics $\widehat{Q}_i^{\pi_i}$ for known policies $\pi_i$, the continuation value is replaced by $\widehat{V}_i^{\pi_i}(s') = \sum_{a'}\pi_i(a'\mid s')\widehat{Q}_i(s',a')$, leaving the linear measurement structure unchanged.

\section{Exact information and illustrative examples}
\label{app:exact_information}

\subsection{Intersecting compatible models}

We first verify Equation~\eqref{eq:compatible_intersection} under exact source values on a common query, candidate support, and model class $\mathcal{D}_x$.
For any index set $I \subseteq \{1,\dots,K\}$, the compatible transition set is $\mathcal{C}_x(I) = \{p \in \mathcal{D}_x : \Phi_x[I,:]p = q_x[I]\}$.
For any two index sets $I_A$ and $I_S$,
\begin{equation}
\label{app:eq:intersection}
\mathcal C_x(I_A\cup I_S)=
\mathcal C_x(I_A)\cap\mathcal C_x(I_S),
\end{equation}
because a vector $p \in \mathcal{D}_x$ satisfies all rows in $I_A \cup I_S$ if and only if it satisfies all rows in $I_A$ and all rows in $I_S$.
When $p_x^\star \in \mathcal{D}_x$, the exact Bellman equations ensure $p_x^\star \in \mathcal{C}_x(I)$ for every $I$.
Adding exact task constraints therefore shrinks the compatible set while preserving $p_x^\star$, with strict shrinkage whenever at least one candidate in $\mathcal{C}_x(I_A)$ violates a constraint in $I_S$.
Repeating exact constraints leaves $\mathcal{C}_x$ unchanged.

\subsection{Global, local, and deterministic identification}

\begin{proposition}[Identification on the simplex]
\label{app:prop:injectivity}
The linear map $p \mapsto \Phi_x p$ is injective on $\Delta_{m_x}$ if and only if
\begin{equation}
\label{app:eq:injectivity}
\ker(\Phi_x)\cap\mathbf1^\perp=\{0\},
\quad\text{equivalently}\quad
\operatorname{rank}
\begin{bmatrix}\Phi_x\\\mathbf1^\top\end{bmatrix}=m_x.
\end{equation}
\end{proposition}
\begin{proof}
The difference $h = p - p'$ of any two simplex vectors satisfies $\mathbf{1}^\top h = 0$.
If $\ker(\Phi_x)\cap\mathbf{1}^\perp = \{0\}$, then $\Phi_x p = \Phi_x p'$ implies $h = 0$.
Conversely, if a nonzero vector $h$ lies in $\ker(\Phi_x)\cap\mathbf{1}^\perp$, then for the uniform center $u = \mathbf{1}/m_x$ and sufficiently small $t > 0$, $u + th$ and $u - th$ are distinct points in $\Delta_{m_x}$ with identical measurements.
The rank condition is equivalent by the rank-nullity theorem.
\end{proof}

Uniquely identifying a specific boundary point $p_x^\star \in \Delta_{m_x}$ is weaker than global injectivity on the entire simplex: it requires only that $h = 0$ be the sole vector satisfying $\Phi_x h = 0$, $\mathbf{1}^\top h = 0$, and $p_x^\star + h \ge 0$.
For example, $\Phi_x = (0, 1, 2)$ uniquely identifies $p_x^\star = (1, 0, 0)^\top$ from $q_x = 0$ because $p_2 + 2p_3 = 0$ with $p \ge 0$ forces $p_2 = p_3 = 0$, even though $(0, 1, 0)^\top$ and $(1/2, 0, 1/2)^\top$ share the same measurement $1$.

For the deterministic vertex class $\mathcal{D}_x = \{e_1,\ldots,e_{m_x}\}$, a true vertex $e_j$ is uniquely identified if and only if column $\Phi_x[:,j]$ differs from every other column $\Phi_x[:,k]$ ($k \ne j$).
The entire deterministic class is identifiable if and only if the columns of $\Phi_x$ are pairwise distinct, which requires far fewer tasks than simplex injectivity in Proposition~\ref{app:prop:injectivity}.

\subsection{The new-task decision example}
\label{app:toy}

We detail the three-successor analytical example summarized in Section~\ref{sec:joint_recovery}.
Consider state space $\{s, z_1, z_2, z_3\}$ and action space $\{a, b\}$.
From state $s$, the true transition distributions over $\Omega_{(s,a)} = \Omega_{(s,b)} = \{z_1, z_2, z_3\}$ are
\begin{equation}
\label{app:eq:toy_transitions}
P^\star(\cdot\mid s,a)=(0.2,0.3,0.5),\qquad
P^\star(\cdot\mid s,b)=(0.6,0.4,0).
\end{equation}
Each state $z_j$ self-loops under both actions and terminates all tasks upon arrival.
Task A gives unit arrival reward only at $z_1$, task B only at $z_2$, and downstream task C only at $z_3$ (with zero reward elsewhere).
The exact Q-values and optimal actions at state $s$ are:
\begin{center}
\begin{tabular}{lccc}
\toprule
Task & $Q^\star(s,a)$ & $Q^\star(s,b)$ & Optimal action at $s$\\
\midrule
A & $0.2$ & $0.6$ & $b$\\
B & $0.3$ & $0.4$ & $b$\\
C & $0.5$ & $0$ & $a$\\
\bottomrule
\end{tabular}
\end{center}
Together, tasks A and B specify the first two coordinates of each transition row, and simplex normalization ($\mathbf{1}^\top p = 1$) uniquely determines the third coordinate, recovering $P^\star$ and identifying action $a$ as optimal for task C.

Neither source task suffices on its own.
Using only task A, the alternative transition rows $\widetilde{P}(\cdot\mid s,a) = (0.2, 0.8, 0)$ and $\widetilde{P}(\cdot\mid s,b) = (0.6, 0, 0.4)$ match all task-A values ($0.2$ and $0.6$) but assign task C values $0$ and $0.4$, reversing C's optimal action to $b$.
Using only task B, the alternative rows $(0.7, 0.3, 0)$ and $(0, 0.4, 0.6)$ similarly match all task-B values while reversing C's optimal action.

\subsection{Invariance to bank partitioning}

For fixed records, feasible sets $\mathcal{D}_x$, and unit record weights, the objective $L_x(p) = \|\widehat{\Phi}_x p - \widehat{q}_x\|_1$ depends only on the pooled multiset of rows, making its minimizer set invariant to how the $K$ records are grouped into banks.
Uniformly duplicating all $K$ records scales $L_x(p)$ by a positive constant without altering its minimizers.
Duplicating only a subset of noisy records changes their relative weight in the $\ell_1$ sum, while adding independently learned estimates of an existing task supplies distinct noisy rows that can alter the empirical fit even though exact repetitions do not shrink $\mathcal{C}_x$.

\section{Learning error and useful predictions}
\label{app:error_analysis}

\subsection{Two-sided value estimation errors}

Under support correctness ($\operatorname{supp}P^\star(\cdot\mid x) \subseteq \Omega_x$), let $\Delta Q_i = \widehat{Q}_i - Q_i^\star$ and $\Delta V_i = \widehat{V}_i - V_i^\star$.
Subtracting the exact Bellman equation $\Phi_x p_x^\star = q_x$ from the empirical residual gives Equation~\eqref{eq:effective_value_error}:
\begin{equation}
\label{app:eq:effective_error}
\varepsilon_x[i]
=\Delta Q_i(s,a)
-\gamma\sum_{s'}P^\star(s'\mid s,a)D_i(s')\Delta V_i(s').
\end{equation}
If $\|\Delta Q_i\|_\infty \le \alpha_i$, the nonexpansiveness of the maximum operator ($|\max_a u_a - \max_a v_a| \le \max_a |u_a - v_a|$) implies $\|\Delta V_i\|_\infty \le \alpha_i$, yielding the worst-case bound
\begin{equation}
\label{app:eq:q_error_bound}
|\varepsilon_x[i]|\le(1+\gamma)\alpha_i,\qquad
\frac{\|\varepsilon_x\|_1}{K}
\le\frac{1+\gamma}{K}\sum_{i=1}^K\alpha_i.
\end{equation}
This derivation requires no independence or zero-mean assumptions on $\Delta Q_i$.

\subsection{Residual control with optimization error}

\begin{proposition}[Residual control]
\label{app:prop:residual}
Let $p_x^\star \in \mathcal{D}_x \subseteq \Delta_{m_x}$ and $L_x(p) = \|\widehat{\Phi}_x p - \widehat{q}_x\|_1$.
If $\widehat{p}_x \in \mathcal{D}_x$ satisfies $L_x(\widehat{p}_x) \le \inf_{p\in\mathcal{D}_x} L_x(p) + \tau_x$ with $\tau_x \ge 0$, then
\begin{equation}
\label{app:eq:approx_residual}
\|\widehat\Phi_x(\widehat p_x-p_x^\star)\|_1
\le2\|\varepsilon_x\|_1+\tau_x.
\end{equation}
\end{proposition}
\begin{proof}
Because $p_x^\star \in \mathcal{D}_x$ is feasible, $L_x(\widehat{p}_x) \le L_x(p_x^\star) + \tau_x = \|\varepsilon_x\|_1 + \tau_x$.
Applying the triangle inequality gives
\[
\|\widehat\Phi_x(\widehat p_x-p_x^\star)\|_1
\le \|\widehat\Phi_x\widehat p_x-\widehat q_x\|_1 + \|\widehat q_x-\widehat\Phi_xp_x^\star\|_1
= L_x(\widehat p_x) + \|\varepsilon_x\|_1
\le 2\|\varepsilon_x\|_1+\tau_x.
\]
\end{proof}
Because $\Delta_{m_x}$ and $\{e_1,\dots,e_{m_x}\}$ are compact and $L_x$ is continuous, the minimum is always attained.

\subsection{Proof of Proposition~\ref{prop:prediction_control}}

We now prove Proposition~\ref{prop:prediction_control} (Equation~\eqref{eq:task_prediction} in Section~\ref{sec:prediction_control}).

\begin{proof}[Proof of Proposition~\ref{prop:prediction_control}]
Let $h = \widehat{p}_x - p_x^\star$.
Since $\widehat{p}_x, p_x^\star \in \mathcal{D}_x \subseteq \Delta_{m_x}$, we have $\mathbf{1}^\top h = 0$ and $\|h\|_1 \le \|\widehat{p}_x\|_1 + \|p_x^\star\|_1 = 2$.
Substituting the decomposition $\psi^\top = c^\top \widehat{\Phi}_x + \beta\mathbf{1}^\top + \eta_x^\top$ and using $\mathbf{1}^\top h = 0$ alongside H\"older's inequality and Proposition~\ref{app:prop:residual} yields
\begin{equation}
\label{app:eq:approx_prediction}
\begin{aligned}
|\psi^\top h|
&=|c^\top\widehat\Phi_xh+\eta_x^\top h|\\
&\le\|c\|_\infty\|\widehat\Phi_xh\|_1
  +\|\eta_x\|_\infty\|h\|_1\\
&\le\|c\|_\infty(2\|\varepsilon_x\|_1+\tau_x)
  +2\|\eta_x\|_\infty.
\end{aligned}
\end{equation}
\end{proof}

When multiple representations $(c, \beta, \eta_x)$ exist for a given target vector $\psi$, Equation~\eqref{eq:task_prediction} holds for every such choice, so the error is bounded by the infimum of the right-hand side over all valid representations.
For a downstream task $(r_{\mathrm{new}}, d_{\mathrm{new}})$ and candidate value function $V$, the target one-step backup vector is $\psi_{V,x}[j] = r_{\mathrm{new}}(s,a,s'_j) + \gamma(1-d_{\mathrm{new}}(s'_j))V(s'_j)$.
If a representation is constructed at a nearby value function $\widetilde{V}$, then $\|\psi_{V,x} - \psi_{\widetilde{V},x}\|_\infty \le \gamma\|V - \widetilde{V}\|_\infty$, contributing at most an additional $2\gamma\|V - \widetilde{V}\|_\infty$ to the remainder term.

\subsection{From measured directions to complete recovery}

When $m_x \ge 2$, define the task-averaged effective error $\bar{e}_x$ and the empirical simplex conditioning modulus $\bar{\kappa}_x$:
\begin{equation}
\label{app:eq:normalized_conditioning}
\bar e_x=\frac{\|\varepsilon_x\|_1}{K},\qquad
\bar\kappa_x=
\inf_{\substack{h\ne0\\\mathbf1^\top h=0}}
\frac{\|\widehat\Phi_xh\|_1}{K\|h\|_1}.
\end{equation}
By homogeneity, the infimum may be restricted to the compact sphere $\{h : \mathbf{1}^\top h = 0, \|h\|_1 = 1\}$, so $\bar{\kappa}_x > 0$ if and only if $\widehat{\Phi}_x$ satisfies the simplex injectivity condition of Proposition~\ref{app:prop:injectivity}.

\begin{corollary}[Complete recovery under stable constraints]
\label{app:cor:recovery}
Under the assumptions of Proposition~\ref{app:prop:residual}, if $\bar{\kappa}_x > 0$, then
\begin{equation}
\label{app:eq:full_recovery}
\|\widehat p_x-p_x^\star\|_1
\le\min\left\{2,\,
\frac{2\bar e_x+\tau_x/K}{\bar\kappa_x}\right\}.
\end{equation}
\end{corollary}
\begin{proof}
Since $h = \widehat{p}_x - p_x^\star$ satisfies $\mathbf{1}^\top h = 0$, the definition of $\bar{\kappa}_x$ in Equation~\eqref{app:eq:normalized_conditioning} and Proposition~\ref{app:prop:residual} give $K\bar{\kappa}_x \|h\|_1 \le \|\widehat{\Phi}_x h\|_1 \le 2K\bar{e}_x + \tau_x$.
Dividing by $K\bar{\kappa}_x$ and noting $\|h\|_1 \le 2$ completes the proof.
\end{proof}
Note that in settings such as Teleporting FourRooms where $K=20$ and $m_x=68$, the augmented matrix has at most $21 < 68$ rows, so $\bar{\kappa}_x = 0$ while boundary transitions and subspace predictions in Proposition~\ref{prop:prediction_control} remain controlled.
For the deterministic vertex class $\mathcal{D}_x = \{e_1,\ldots,e_{m_x}\}$ with true successor index $j^\star$, if the column separation satisfies
\[
g_x=\min_{j\ne j^\star}
\|\widehat\Phi_x[:,j]-\widehat\Phi_x[:,j^\star]\|_1
>2\|\varepsilon_x\|_1,
\]
then exact column matching ($\tau_x = 0$) uniquely recovers $e_{j^\star}$, since $L_x(e_{j^\star}) = \|\varepsilon_x\|_1 < g_x - \|\varepsilon_x\|_1 \le L_x(e_j)$ for all $j \ne j^\star$.

\subsection{Misspecified supports and model classes}
\label{app:support_error}

Suppose the true full-state transition distribution $p_x^{\mathrm{full}} \in \Delta_{|\mathcal{S}|}$ does not lie in the restricted support or model class.
Let $\iota_x p \in \Delta_{|\mathcal{S}|}$ extend any vector $p \in \mathcal{D}_x \subseteq \Delta_{m_x}$ by assigning zero mass outside $\Omega_x$, and choose any feasible reference $p_0 \in \mathcal{D}_x$.
Let $\widehat{\Phi}_x^{\mathrm{full}} \in \mathbb{R}^{K \times |\mathcal{S}|}$ denote the empirical measurement matrix over all states, and define
\begin{equation}
\label{app:eq:support_bias}
\begin{aligned}
\varepsilon_x^{\mathrm{full}}
&=\widehat q_x-\widehat\Phi_x^{\mathrm{full}}p_x^{\mathrm{full}},\\
b_0&=\widehat\Phi_x^{\mathrm{full}}p_x^{\mathrm{full}}
-\widehat\Phi_xp_0,\qquad
a_0=\tfrac12\|\iota_xp_0-p_x^{\mathrm{full}}\|_1.
\end{aligned}
\end{equation}
Comparing $\widehat{p}_x \in \mathcal{D}_x$ against the feasible reference $p_0 \in \mathcal{D}_x$ via the triangle inequality yields
\begin{equation}
\label{app:eq:biased_reference}
\|\widehat\Phi_x(\widehat p_x-p_0)\|_1
\le2\|\varepsilon_x^{\mathrm{full}}+b_0\|_1+\tau_x.
\end{equation}
For any full-state function $f \in \mathbb{R}^{|\mathcal{S}|}$ with $\operatorname{span}(f) = \max f - \min f$, the zero-sum property of $\iota_x p_0 - p_x^{\mathrm{full}}$ implies $|f^\top(\iota_x p_0 - p_x^{\mathrm{full}})| \le a_0 \operatorname{span}(f)$, and hence $|b_0[i]| \le a_0 \operatorname{span}(\widehat{\Phi}_x^{\mathrm{full}}[i,:])$.
When $\bar{\kappa}_x > 0$, the full-state $\ell_1$ recovery error satisfies
\begin{equation}
\label{app:eq:misspecified_recovery}
\|\iota_x\widehat p_x-p_x^{\mathrm{full}}\|_1
\le\min\left\{2,\,
2a_0+
\frac{2\|\varepsilon_x^{\mathrm{full}}+b_0\|_1+\tau_x}
{K\bar\kappa_x}\right\}.
\end{equation}
For simplex recovery ($\mathcal{D}_x = \Delta_{m_x}$) with out-of-support mass $\rho_x = P^\star(\mathcal{S}\setminus\Omega_x \mid x) < 1$, choosing $p_0$ as the conditional distribution of $P^\star$ on $\Omega_x$ attains the minimal possible approximation distance $a_0 = \rho_x$.
Similarly, for any full-state target function $\psi \in \mathbb{R}^{|\mathcal{S}|}$ whose restriction to $\Omega_x$ satisfies $\psi_{\Omega_x}^\top = c^\top \widehat{\Phi}_x + \beta\mathbf{1}^\top + \eta_x^\top$, inserting $\iota_x p_0$ yields the misspecified prediction bound
\begin{equation}
\label{app:eq:misspecified_prediction}
\begin{aligned}
|\psi^\top(\iota_x\widehat p_x-p_x^{\mathrm{full}})|
\le{}&\|c\|_\infty
(2\|\varepsilon_x^{\mathrm{full}}+b_0\|_1+\tau_x)\\
&+2\|\eta_x\|_\infty+a_0\operatorname{span}(\psi).
\end{aligned}
\end{equation}

\subsection{A biased supplemental bank can worsen recovery}
\label{app:biased_example}

To see why adding collinear, noisy tasks can degrade recovery, consider states $\{s, z_1, z_2\}$, a single action $a$, and candidate support $\Omega_{(s,a)} = \{z_1, z_2\}$ with true transition probabilities $p^\star = (1, 0)^\top$.
Both $z_1$ and $z_2$ self-loop and terminate all tasks on arrival.
 Consider an anchor task and two supplemental tasks with arrival rewards and source Q-estimates at $(s,a)$ given by:
\begin{center}
\begin{tabular}{lccc}
\toprule
Task & $(r(z_1),r(z_2))$ & $Q^\star(s,a)$ & $\widehat Q(s,a)$\\
\midrule
Anchor & $(1,0)$ & $1$ & $1$\\
Supplement 1 & $(2,1)$ & $2$ & $1$\\
Supplement 2 & $(3,2)$ & $3$ & $2$\\
\bottomrule
\end{tabular}
\end{center}
Because $z_1$ and $z_2$ are terminal, each task's backup row equals its arrival reward vector, which differs from the anchor row only by a constant shift $\mathbf{1}^\top$.
Parameterizing candidate distributions as $p(t) = (t, 1-t)^\top$ for $t \in [0,1]$, the anchor objective is $|t - 1| = 1 - t$, which is uniquely minimized at the true distribution $t = 1$.
However, the two supplemental tasks suffer from a downward value bias of $-1$, yielding the joint objective
\[
|t-1|+|(1+t)-1|+|(2+t)-2|=1+t,
\]
which is uniquely minimized at $t = 0$, incurring the maximum possible $\ell_1$ error of $2$.
Here the supplemental tasks contribute no new direction beyond $\mathbf{1}^\top$ while outvoting the accurate anchor through biased observations.

\section{From model error to planning performance}
\label{app:planning}

We next record standard perturbation bounds connecting uniform transition accuracy across $\mathcal{S}\times\mathcal{A}$ to the policy performance of downstream value iteration.

\subsection{Common task and uniform transition error}

Fix a downstream task $(r, d)$ with bounded reward $|r(s,a,s')| \le R$, continuation indicator $D(s') = 1 - d(s')$, and discount $\gamma \in [0,1)$.
For any transition kernel $M$ and stationary policy $\pi$, define the policy evaluation and optimality operators
\begin{equation}
\label{app:eq:planning_operators}
\begin{aligned}
(T_M^\pi v)(s)
&=\sum_a\pi(a\mid s)\sum_{s'}M(s'\mid s,a)
   [r(s,a,s')+\gamma D(s')v(s')],\\
(T_M v)(s)
&=\max_a\sum_{s'}M(s'\mid s,a)
   [r(s,a,s')+\gamma D(s')v(s')].
\end{aligned}
\end{equation}
Both operators are $\gamma$-contractions in $\|\cdot\|_\infty$ with unique fixed points $V_M^\pi$ and $V_M^\star$ bounded in supremum norm by $R/(1-\gamma)$.
Define the uniform transition error between the true kernel $P^\star$ and recovered kernel $\widehat{P}$ as
\begin{equation}
\label{app:eq:uniform_transition_error}
\delta_P=\sup_{s,a}
\|P^\star(\cdot\mid s,a)-\widehat P(\cdot\mid s,a)\|_1.
\end{equation}

\subsection{Infinite-horizon value and policy comparisons}

\begin{proposition}[Uniform model comparison]
\label{app:prop:model_comparison}
Under the above assumptions, every stationary policy $\pi$ satisfies
\begin{equation}
\label{app:eq:model_value_comparison}
\|V_{P^\star}^\pi-V_{\widehat P}^\pi\|_\infty
\le B,
\qquad
\|V_{P^\star}^\star-V_{\widehat P}^\star\|_\infty
\le B,
\qquad
B=\frac{R\delta_P}{(1-\gamma)^2}.
\end{equation}
If a stationary policy $\widehat{\pi}$ planned in $\widehat{P}$ has model-side suboptimality $\eta_{\rm plan} = \|V_{\widehat{P}}^\star - V_{\widehat{P}}^{\widehat{\pi}}\|_\infty$, then its regret in the true environment satisfies
\begin{equation}
\label{app:eq:infinite_planning_regret}
\|V_{P^\star}^\star-V_{P^\star}^{\widehat\pi}\|_\infty
\le \frac{2R\delta_P}{(1-\gamma)^2}+\eta_{\rm plan}.
\end{equation}
\end{proposition}

\begin{proof}
For any value vector $v$ with $\|v\|_\infty \le R/(1-\gamma)$, the backup function $f_{v,s,a}(s') = r(s,a,s') + \gamma D(s')v(s')$ satisfies $\|f_{v,s,a}\|_\infty \le R/(1-\gamma)$, so H\"older's inequality yields
\begin{equation}
\label{app:eq:one_backup_model_error}
\left|\sum_{s'}[P^\star(s'\mid s,a)-\widehat P(s'\mid s,a)]f_{v,s,a}(s')\right|
\le \frac{R\delta_P}{1-\gamma}.
\end{equation}
Averaging over $\pi(a\mid s)$ or taking $\max_a$ preserves this bound.
Setting $v = V_{\widehat{P}}^\pi$, the fixed-point identity and $\gamma$-contraction of $T_{P^\star}^\pi$ give $\|V_{P^\star}^\pi - V_{\widehat{P}}^\pi\|_\infty \le \gamma\|V_{P^\star}^\pi - V_{\widehat{P}}^\pi\|_\infty + R\delta_P/(1-\gamma)$, proving the first bound in Equation~\eqref{app:eq:model_value_comparison}; the second follows identically from $T_{P^\star}$ and $T_{\widehat{P}}$.
Expanding $V_{P^\star}^\star - V_{P^\star}^{\widehat{\pi}} = (V_{P^\star}^\star - V_{\widehat{P}}^\star) + (V_{\widehat{P}}^\star - V_{\widehat{P}}^{\widehat{\pi}}) + (V_{\widehat{P}}^{\widehat{\pi}} - V_{P^\star}^{\widehat{\pi}})$ and applying the triangle inequality gives Equation~\eqref{app:eq:infinite_planning_regret}.
\end{proof}

Note that because arrival rewards $r(s,a,s')$ depend on $s'$, changing the transition kernel alters expected immediate rewards as well as continuation values, so no extra factor of $\gamma$ appears in the numerator of $B$.
If value iteration in $\widehat{P}$ terminates at a value estimate $v$ with Bellman residual $\rho = \|T_{\widehat{P}}v - v\|_\infty$ and extracts $\widehat{\pi}$ greedily from $T_{\widehat{P}}v$, standard contraction bounds give
\begin{equation}
\label{app:eq:vi_residual_policy_error}
\eta_{\rm plan}\le\frac{2\gamma\rho}{1-\gamma}.
\end{equation}

\subsection{Finite-horizon evaluation}

Because our tabular experiments evaluate policies over a finite horizon $H$, let $V_{M,h}^\pi$ and $V_{M,h}^\star$ denote the $h$-step value of policy $\pi$ and the $h$-step optimal value under kernel $M$ (with $V_{M,0}^\pi = V_{M,0}^\star = 0$).
Define the finite-horizon scaling constants
\begin{equation}
\label{app:eq:finite_horizon_constants}
S_h=\sum_{t=0}^{h-1}\gamma^t,
\qquad
C_h=\sum_{t=0}^{h-1}(t+1)\gamma^t,
\qquad S_0=C_0=0.
\end{equation}

\begin{proposition}[Finite-horizon comparison]
\label{app:prop:finite_horizon_comparison}
For any horizon $H \ge 1$, both $\|V_{P^\star,H}^\pi - V_{\widehat{P},H}^\pi\|_\infty$ and $\|V_{P^\star,H}^\star - V_{\widehat{P},H}^\star\|_\infty$ are bounded by $R\delta_P C_H$.
Consequently, for any output policy $\widehat{\pi}$ with $H$-step model suboptimality $\zeta_H = \|V_{\widehat{P},H}^\star - V_{\widehat{P},H}^{\widehat{\pi}}\|_\infty$,
\begin{equation}
\label{app:eq:finite_horizon_regret}
\|V_{P^\star,H}^\star-V_{P^\star,H}^{\widehat\pi}\|_\infty
\le 2R\delta_P C_H+\zeta_H.
\end{equation}
\end{proposition}

\begin{proof}
Since $\|V_{M,h-1}^\pi\|_\infty \le R S_{h-1}$, the $h$-step backup test function has supremum norm at most $R + \gamma R S_{h-1} = R S_h$.
Letting $E_h$ bound the $h$-step value discrepancy between $P^\star$ and $\widehat{P}$, splitting the one-step backup into continuation and kernel differences gives
\begin{equation}
\label{app:eq:finite_horizon_error_recursion}
E_0=0,
\qquad E_h\le\gamma E_{h-1}+R\delta_P S_h.
\end{equation}
Since $C_h = \gamma C_{h-1} + S_h$, induction yields $E_H \le R\delta_P C_H$, and the three-term triangle inequality decomposition yields Equation~\eqref{app:eq:finite_horizon_regret}.
\end{proof}

\subsection{Initial-state averages and normalized returns}

For any initial-state distribution $\mu$, let $J_{M,H}^\pi = \mathbb{E}_{s\sim\mu}[V_{M,H}^\pi(s)]$ and $J_{M,H}^\star = \mathbb{E}_{s\sim\mu}[V_{M,H}^\star(s)]$.
Whenever $J_{P^\star,H}^\star > 0$, Proposition~\ref{app:prop:finite_horizon_comparison} bounds the normalized return gap:
\begin{equation}
\label{app:eq:normalized_return_gap}
1-\frac{J_{P^\star,H}^{\widehat\pi}}{J_{P^\star,H}^\star}
\le\frac{2R\delta_P C_H+\zeta_H}{J_{P^\star,H}^\star}.
\end{equation}
When empirical evaluation normalizes by a stationary policy planned via infinite-horizon value iteration on $P^\star$, the denominator evaluates that fixed reference policy over $H$ steps.

\section{Solvers and implementation}
\label{app:implementation}

This section details the complete finite-state recovery and planning procedure as well as the continuous-state parametric interface.

\subsection{Complete finite-state procedure}
\label{app:full_algorithm}

Algorithm~\ref{alg:q_map_fusion_full} expands Algorithm~\ref{alg:q_map_fusion} from the main text, making value caching, LP slack variables, numerical feasibility checks, and stopping rules explicit.
In Algorithm~\ref{alg:q_map_fusion_full}, the accepted value iterate $V$ after the final assignment $V \gets U$ corresponds to $V_t$ in Algorithm~\ref{alg:q_map_fusion}.

\begin{algorithm}[h]
\caption{Finite-state Q-Map Fusion: complete recovery and planning procedure}
\label{alg:q_map_fusion_full}
\begin{algorithmic}[1]
\Require Records $\mathcal B$ under the stated Bellman convention;
finite $\mathcal S,\mathcal A$; $\gamma\in[0,1)$
\Require Ordered supports $\{\Omega_x\}$; row classes $\{\mathcal D_x\}$;
LP solver configuration; numerical feasibility tolerances; discrete tie rules
\Require New task $(r_{\rm new},d_{\rm new})$; planning tolerance $\epsilon_V>0$
\Ensure Recovered kernel $\widehat P$ and policy $\widehat\pi$, or solver failure
\State Cache $C_i(z)\gets0$ if $d_i(z)=1$, else
       $\max_{a'}\widehat Q_i(z,a')$, for every $i,z$.
\State Initialize $\widehat P(s'\mid s,a)\gets0$ for all $s,a,s'$.
\For{each $x=(s,a)\in\mathcal S\times\mathcal A$}
    \State Form $\widehat q_x[i]\gets\widehat Q_i(s,a)$ and
    $\widehat\Phi_x[i,j]\gets r_i(s,a,s'_j)+\gamma C_i(s'_j)$ for every $i,j$.
    \If{$\mathcal D_x=\{e_1,\ldots,e_{m_x}\}$}
        \State $j_x\gets\arg\min_{1\le j\le m_x}
        \sum_{i=1}^K|\widehat\Phi_x[i,j]-\widehat q_x[i]|$;
        $\widehat p_x\gets e_{j_x}$, using the fixed tie rule.
    \Else \Comment{$\mathcal D_x=\Delta_{m_x}$}
        \State Solve $\min_{p,u}\mathbf1^\top u$ subject to
        $-u\le\widehat\Phi_xp-\widehat q_x\le u$,
        $p\ge0$, $\mathbf1^\top p=1$, $u\ge0$.
        \State \Return failure if the solver reports failure.
        \State Take its probability vector as $\widehat p_x$;
        \Return failure if it violates the declared numerical probability checks.
    \EndIf
    \State $\widehat P(s'_j\mid s,a)\gets\widehat p_x[j]$
    for $j=1,\ldots,m_x$.
\EndFor
\State $V\gets0$; $U\gets\mathcal T_{\rm new}^{\widehat P}V$.
\While{$\|U-V\|_\infty>\epsilon_V$}
    \State $V\gets U$; $U\gets\mathcal T_{\rm new}^{\widehat P}V$.
\EndWhile
\State $V\gets U$. \Comment{Accept the last value update.}
\State $\widehat\pi(s)\gets\arg\max_{a\in\mathcal A}
       b_V^{\widehat P}(s,a)$ for every $s$, using the fixed tie rule.
\State \Return $(\widehat P,\widehat\pi)$.
\end{algorithmic}
\end{algorithm}
% \FloatBarrier

\subsection{Stochastic LP and deterministic column matching}

For each query $x=(s,a)$ with stochastic row class $\mathcal{D}_x = \Delta_{m_x}$, introducing slack variables $u \in \mathbb{R}^K$ converts Equation~\eqref{eq:joint_inversion} into the linear program
\begin{equation}
\label{eq:app_full_lp}
\begin{aligned}
\min_{p,u}\quad &\mathbf1^\top u\\
\text{subject to}\quad
&\widehat\Phi_xp-\widehat q_x\le u,\\
&\widehat q_x-\widehat\Phi_xp\le u,\\
&\mathbf1^\top p=1,\qquad p\ge0,\quad u\ge0.
\end{aligned}
\end{equation}
At any feasible $p$, the optimal slack is $u_i = |(\widehat{\Phi}_x p - \widehat{q}_x)_i|$, establishing exact equivalence to minimizing $\|\widehat{\Phi}_x p - \widehat{q}_x\|_1$ over $\Delta_{m_x}$.
Furthermore, any dual-feasible vector $y \in [-1,1]^K$ yields a lower bound $\ell_x = \min_{1\le j\le m_x}(\widehat{\Phi}_x^\top y)_j - \widehat{q}_x^\top y \le L_x(p)$ for all $p \in \Delta_{m_x}$, so a primal--dual gap $L_x(\widehat{p}_x) - \ell_x \le \tau_x$ certifies the optimization-gap condition in Proposition~\ref{prop:prediction_control}.

For deterministic dynamics ($\mathcal{D}_x = \{e_1,\dots,e_{m_x}\}$), Equation~\eqref{eq:joint_inversion} enumerates the $m_x$ candidate columns directly:
\begin{equation}
\label{eq:app_column_matching}
\widehat j\in\arg\min_{1\le j\le m_x}
\sum_{i=1}^{K}
\left|\widehat\Phi_x[i,j]-\widehat q_x[i]\right|,
\qquad \widehat p_x=e_{\widehat j}.
\end{equation}

\subsection{Candidate supports and computational complexity}

Caching $\widehat{V}_i(s) = \max_a \widehat{Q}_i(s,a)$ requires $O(K|\mathcal{S}||\mathcal{A}|)$ operations and $O(K|\mathcal{S}|)$ memory.
Forming $\widehat{\Phi}_x$ at query $x$ takes $O(K m_x)$ operations, which is also the exact cost of deterministic column matching.
For stochastic rows, each LP has $m_x + K$ variables and $2K + 1$ linear constraints, and all $|\mathcal{S}||\mathcal{A}|$ row problems decouple completely.

\subsection{Task scales and value-iteration stopping bound}

Because Equation~\eqref{eq:joint_inversion} sums unnormalized residuals across records, scaling a task's reward and Q-values by a positive constant scales its residual proportionally.
During planning, Algorithm~\ref{alg:q_map_fusion_full} stops when $\|U - V\|_\infty \le \epsilon_V$, accepts $U = \mathcal{T}_{\rm new}^{\widehat{P}}V$, and recomputes greedy actions from $b_U^{\widehat{P}}$.
By $\gamma$-contraction of $T = \mathcal{T}_{\rm new}^{\widehat{P}}$, the Bellman residual at the accepted iterate $U$ satisfies
\[
\|TU-U\|_\infty=\|TU-TV\|_\infty
\le\gamma\|U-V\|_\infty\le\gamma\epsilon_V,
\]
which guarantees $\|U - V_{\widehat{P}}^\star\|_\infty \le \gamma\epsilon_V/(1-\gamma)$ and bounds the induced policy suboptimality $\eta_{\rm plan}$ via Equation~\eqref{app:eq:vi_residual_policy_error}.

\subsection{Parametric realization interface}
\label{app:parametric_interface}

In continuous state spaces, minimizing Equation~\eqref{eq:parametric_inversion} fits a shared deterministic network $f_\theta(s,a)$ across queries sampled from $\mu$.
The predicted state $f_\theta(s,a)$ is fed into the known reward functions, termination predicates, and frozen Q-networks, using input gradients $\nabla_{s'} \widehat{Q}_i(s',a')$ at $s' = f_\theta(s,a)$ to update $\theta$.
Concrete network architectures, query distributions, and grid-based value-iteration settings for our continuous-control benchmarks are detailed in Appendix~\ref{expapp:v8_continuous}.

\section{Input preparation and evaluation interface}
\label{app:protocols}

This section summarizes the shared FourRooms environment structure, information-access boundaries, and numerical conventions across our tabular studies (full per-trial records are in Appendices~\ref{expapp:v8_fourrooms}--\ref{expapp:v8_noise}).

\subsection{FourRooms geometry and candidate supports}

FourRooms consists of 68 open cells and four cardinal actions in an $11\times11$ grid, partitioned by walls along row 5 and column 5 with four connecting doors at $(5,3), (5,7), (3,5)$, and $(7,5)$.
Deterministic moves follow the requested direction (remaining in place on wall collisions); Windy moves follow the requested direction with probability $0.5$ and either orthogonal direction with probability $0.25$; Teleporting moves act deterministically except when departing from $\mathcal{Z}_{\mathrm{tele}} = \{(4,4),(4,6),(6,4),(6,6)\}$, where every action transitions uniformly to the 16 interior cells of the diagonally opposite room.
Table~\ref{tab:app_support_banks} lists the candidate supports $\Omega_x$, row classes $\mathcal{D}_x$, and source goal counts used in the FourRooms bank-expansion experiments.

\begin{table*}[h]
\centering
\caption{FourRooms bank-expansion inputs. Goal counts denote anchor and fused totals.}
\label{tab:app_support_banks}
\begin{tabularx}{\textwidth}{@{}lXlc@{}}
\toprule
Dynamics & Candidate successors $\Omega_x$ & Model class $\mathcal{D}_x$ & Goals: anchor/fused\\
\midrule
Deterministic & All 68 open states & One-hot vertices & $1/3$\\
Windy & Current state and legal cardinal neighbors (at most 5)
      & Simplex $\Delta_{m_x}$ & $1/4$\\
Teleporting & All 68 open states & Simplex $\Delta_{m_x}$ & $5/20$\\
\bottomrule
\end{tabularx}
\end{table*}

\subsection{Task banks and synchronous Q-learning}

For each trial seed $z$, eligible source goals exclude held-out test goals and unsafe cells and are ordered via \texttt{np.random.default\_rng(12000 + z)}.
The anchor bank takes the first $K_A$ goals and the supplemental bank takes the next $K_F - K_A$ disjoint goals.
Stochastic variants assign $+1$ arrival reward at the goal and $0$ elsewhere; deterministic variants add fixed background rewards drawn from $-\mathrm{Uniform}(0,1)$ (seed $30000+z$) to ensure distinct non-goal measurements across tasks.

Each bank initializes $Q_i^{(0)} = 0$ and runs $T = 20{,}000$ synchronous sweeps with discount $\gamma = 0.99$ and linearly decaying learning rate $\alpha_t$ from $0.2$ to $0.01$:
\begin{equation}
\label{eq:app_q_training_target}
\begin{aligned}
y_i^{(t)}(s,a)&=r_i(s')+\gamma\bigl(1-d_i(s')\bigr)
\max_{a'}Q_i^{(t)}(s',a'),\\
Q_i^{(t+1)}(s,a)&=(1-\alpha_t)Q_i^{(t)}(s,a)
+\alpha_t y_i^{(t)}(s,a),
\end{aligned}
\end{equation}
where tasks within the same bank share one sampled successor $s'$ per state--action pair at each sweep (using independent streams $40000+10z$ and $40000+10z+1$ for the anchor and supplemental banks).

\subsection{Information access and resource accounting}

Table~\ref{tab:app_access} summarizes the strict separation between source Q-learning, trajectory-free model recovery and planning, and true-environment evaluation.
For $T$ synchronous sweeps across $B$ banks with $K_b$ tasks in bank $b$, source training uses $TB|\mathcal{S}||\mathcal{A}|$ transition draws and $T|\mathcal{S}||\mathcal{A}|\sum_{b=1}^B K_b$ scalar Q-updates.

\begin{table*}[h]
\centering
\caption{Information access across experimental stages.}
\label{tab:app_access}
\begin{tabularx}{\textwidth}{@{}l>{\raggedright\arraybackslash}X>{\raggedright\arraybackslash}X@{}}
\toprule
Stage & Permitted inputs & Output\\
\midrule
Source Q-learning & Environment transitions; source rewards, termination rules, and discount $\gamma$ & Frozen task Q-functions.\\
Recovery and planning & Frozen Q queries, source task definitions, candidate supports $\Omega_x$, model class $\mathcal{D}_x$, and new task $(r_{\rm new}, d_{\rm new})$ & Shared transition model $\widehat{P}$ and downstream policy $\widehat{\pi}$.\\
Evaluation & True kernel $P^\star$, held-out tasks, initial state distribution, and planned policy $\widehat{\pi}$ & Transition MSE and normalized returns.\\
\bottomrule
\end{tabularx}
\end{table*}

\subsection{Held-out tasks and evaluation metrics}

Table~\ref{tab:app_held_out_tasks} lists the held-out target goals (reward $+1$, terminal) and unsafe hazard cells (reward $0$, terminal) for the development (seeds $0$--$2$) and confirmation (seeds $3$--$5$) phases.

\begin{table*}[t]
\centering
\caption{Held-out target and unsafe cell coordinates in FourRooms. $\mathcal{Z}_{\mathrm{tele}}$ denotes the four teleport cells.}
\label{tab:app_held_out_tasks}
\begin{tabularx}{\textwidth}{@{}llcX@{}}
\toprule
Phase & Applicable dynamics & Target & Unsafe states\\
\midrule
Development & All (common task U) & $(9,1)$ & $(5,3)$\\
& Deterministic / Windy (task M) & $(9,9)$ & $(3,5),(5,3)$\\
& Teleporting (task M) & $(9,9)$ & $\mathcal Z_{\mathrm{tele}}$\\
\addlinespace
Confirmation & All (common task U) & $(1,9)$ & $(5,7)$\\
& Deterministic / Windy (task M) & $(1,1)$ & $(5,7),(7,5)$\\
& Teleporting (task M) & $(1,1)$ & $\mathcal Z_{\mathrm{tele}}$\\
\bottomrule
\end{tabularx}
\end{table*}

Full-kernel transition MSE is evaluated across all $|\mathcal{S}|^2|\mathcal{A}| = 68^2 \times 4$ entries, including zero entries outside $\Omega_x$:
\begin{equation}
\label{eq:app_transition_mse}
\operatorname{MSE}(\widehat P,P^\star)=
\frac{\sum_{s,a,s'}
\bigl(\widehat P(s'\mid s,a)-P^\star(s'\mid s,a)\bigr)^2}
{|\mathcal S|^2|\mathcal A|}.
\end{equation}
Downstream policies are evaluated under $P^\star$ over $H=200$ discounted steps via exact dynamic programming from $v_0 = 0$:
\begin{equation}
\label{eq:app_finite_evaluation}
v_{h+1}(s)=\sum_a\pi(a\mid s)\sum_{s'}P^\star(s'\mid s,a)
\bigl[r(s')+\gamma(1-d(s'))v_h(s')\bigr],
\end{equation}
averaged uniformly over all nonterminal open initial states $\mu$ to obtain $J_H(\pi) = \mu^\top v_H$, and normalized by $J_H(\pi_{\rm ref})$ for the stationary reference policy $\pi_{\rm ref}$ planned with $P^\star$.

\subsection{Numerical conventions across finite-state protocols}
\label{app:windy_controls}

Table~\ref{tab:app_unresolved_settings} summarizes the numerical solver and planning conventions used in the FourRooms bank-expansion experiments (Section~\ref{sec:exp_v8_fourrooms} and Appendix~\ref{expapp:v8_fourrooms}) alongside the tightened verification checks used in the subsequent Windy acquisition-budget and perturbation control studies (Sections~\ref{sec:exp_v8_resources}--\ref{sec:exp_v8_noise} and Appendices~\ref{expapp:v8_records}--\ref{expapp:v8_noise}).

\begin{table*}[t]
\centering
\caption{Summary of numerical solver and planning conventions across the finite-state experimental protocols.}
\label{tab:app_unresolved_settings}
\begin{tabularx}{\textwidth}{@{}lXX@{}}
\toprule
Component & Bank-expansion study (Sec.~\ref{sec:exp_v8_fourrooms}) & Controlled Windy studies (Secs.~\ref{sec:exp_v8_resources}--\ref{sec:exp_v8_noise})\\
\midrule
LP solver & SciPy HiGHS (\texttt{method="highs"}). & SciPy HiGHS dual simplex ($10^{-9}$ primal/dual tolerances) with interior-point cross-checks.\\
Returned probabilities & Negative entries clipped to $0$ and row sum renormalized to $1$. & Stored directly without clipping or renormalization; verified for mass and nonnegativity.\\
Discrete tie rule & First minimizing column / first maximizing action index. & First minimizing column / first maximizing action index.\\
Value iteration & Initialized at $0$; cap $10{,}000$ iterations; stopping tolerance $10^{-12}$ on Q iterates. & Initialized at $0$; cap $20{,}000$ iterations; stopping tolerance $10^{-12}$ on $V$ iterates with backup recomputation.\\
Terminal-source rows & Updated during Q-learning and retained during recovery. & Updated during Q-learning and retained during recovery.\\
Reference policy & Stationary policy planned in $P^\star$, evaluated over $H=200$ steps. & Stationary infinite-horizon policy planned in $P^\star$, evaluated over $H=200$ steps.\\
\bottomrule
\end{tabularx}
\end{table*}

%% file: sec/X_suppl_2.tex
\section{Experimental design and evaluation units}
\label{expapp:v8_protocols}

The main text presents four experimental studies: Section~\ref{sec:exp_v8_fourrooms} expands source goal banks in FourRooms; Section~\ref{sec:exp_v8_continuous} consolidates specialist agents to recover a continuous dynamics model for new control tasks; Section~\ref{sec:exp_v8_resources} compares learning new goals against relearning existing goals at matched acquisition budgets; and Section~\ref{sec:exp_v8_noise} varies source-task similarity and two-sided Q-value noise.
This appendix provides their complete implementation details, evaluation metrics, and per-trial results in the same order.

Each experiment recovers a single shared transition model for a given environment and source-bank configuration.
Downstream rewards and termination rules enter only during value-iteration planning after model recovery; no new-task Q-function is supplied to the inverse fit.
While the finite-state studies compare a smaller anchor bank against expanded source-task coverage, the continuous-state study compares a single agent trained on four goals against two specialist agents trained separately on disjoint pairs of those same four goals.

The statistical replication units are kept distinct across studies.
FourRooms confirmation varies source Q-learning across three trial seeds per dynamics variant.
The acquisition-budget study varies source goals and sampling streams across six paired seeds in the Windy kernel.
The perturbation study varies reward and noise realizations across six paired seeds in that same kernel.
The continuous-state study holds the pre-trained source agents fixed and varies three world-model initialization seeds.
Test tasks and evaluation initial states are nested within each fitted model; all specified test tasks are included in every reported environment mean.

\paragraph{Information access across stages.}
Source-agent training uses environment transitions.
Model recovery uses only the frozen Q-functions, known source rewards and termination rules, and prescribed query inputs, without next-state supervision.
Ground-truth dynamics are used subsequently for policy evaluation and reference planning (and to compute exact optimal Q-functions prior to adding noise in the perturbation study).

\section{Finite-state recovery and confirmation}
\label{expapp:v8_fourrooms}

\subsection{Environment, source records, and acquisition}
\label{expapp:v8_fourrooms_protocol}

\paragraph{Layout and dynamics.}
FourRooms has $68$ open cells in an $11\times11$ layout.
Interior coordinates run from $1$ to $9$; row $5$ and column $5$ are walls except for four doors at $(5,3),(5,7),(3,5),$ and $(7,5)$.
States are indexed in row-major order.
Actions are up, right, down, and left, with wall collisions leaving the state unchanged.
Deterministic dynamics execute the selected move.
Windy dynamics execute the selected move with probability $0.5$ and either orthogonal direction with probability $0.25$ (candidate support $\Omega_x$ contains the current cell and legal cardinal neighbors, $m_x \le 5$).
Teleporting dynamics are deterministic except when departing from $(4,4),(4,6),(6,4),$ or $(6,6)$, where every action transitions uniformly to the $16$ interior cells of the diagonally opposite room ($m_x = 68$).
A downstream task that terminates upon entering a teleport cell prevents any subsequent teleportation step.

\paragraph{Source tasks and Q-learning.}
For each trial seed $z$, we exclude that phase's test goals and unsafe cells from the candidate training-goal pool.
NumPy's \texttt{default\_rng} with seed $12000+z$ permutes the remaining open state indices: the first $K_F$ entries define the fused source goals, with the first $K_A$ forming the anchor bank and the remaining $K_F - K_A$ forming the supplemental bank.
In the stochastic variants, each source task assigns $+1$ arrival reward at its goal and $0$ elsewhere, terminating upon goal arrival.
In the deterministic variant, source tasks assign fixed independent $-\mathrm{Uniform}[0,1)$ background rewards (generated with seed $30000+z$) and overwrite the goal arrival reward with $+1$.

\begin{table}[h]
\centering\small
\setlength{\tabcolsep}{4pt}
\caption{\textbf{FourRooms bank-expansion acquisition budgets.}
A/F denote Anchor and Fusion. One bank of $20{,}000$ sweeps across $68$ states and $4$ actions uses $5.44$M transition draws, shared across the tasks within that bank.}
\label{tab:expapp_v8_fourrooms_budgets}
\begin{tabular*}{\linewidth}{@{\extracolsep{\fill}}lrrr@{}}
\toprule
Dynamics & Records A/F & Draws A/F (M) & Updates A/F (M)\\
\midrule
Deterministic & 1/3 & 5.44/10.88 & 5.44/16.32\\
Windy & 1/4 & 5.44/10.88 & 5.44/21.76\\
Teleporting & 5/20 & 5.44/10.88 & 27.20/108.80\\
\bottomrule
\end{tabular*}
\end{table}

All Q tables are initialized at zero in 64-bit floating point with discount $\gamma=0.99$.
Each of $20{,}000$ synchronous sweeps draws one successor state per state--action pair from the true transition kernel (Table~\ref{tab:expapp_v8_fourrooms_budgets}).
Tasks within the same bank share these transition draws while maintaining separate rewards, termination masks, and Q arrays.
Updates use the preceding sweep's Q values with learning rate $\alpha_t = 0.2 - 0.19t/19999$ for $t=0,\ldots,19999$.
The anchor and supplemental banks use independent random streams seeded by $40000+10z$ and $40001+10z$.
Currently terminal source rows are updated like all other rows; termination masks continuation only at the sampled successor.
Fusion concatenates the frozen anchor and supplemental banks without retraining.

\paragraph{Model class and solver conventions.}
Deterministic recovery evaluates all $68$ candidate successors and selects the first column minimizing the summed absolute Bellman residual.
Windy recovery uses the current cell and all legal cardinal neighbors as the candidate support $\Omega_x$ for every action, while Teleporting recovery uses all $68$ open states.
Both stochastic variants minimize the unweighted $\ell_1$ objective in Equation~\eqref{eq:joint_inversion} over the simplex $\Delta_{m_x}$ via SciPy's \texttt{linprog(method="highs")}, clipping negative numerical entries to zero and renormalizing each row to unit mass.
Downstream value iteration initializes action values at zero, iterates until the maximum change falls below $10^{-12}$ (with a $10{,}000$-iteration cap), and selects the first maximizing action index.

\subsection{Confirmation protocol and complete trial outcomes}

Development used seeds $0$--$2$ on lower-room goals, while confirmation evaluated seeds $3$--$5$ on mirrored upper-room goals with all algorithmic and hyperparameter settings held fixed.
In the confirmation phase, task U sets the goal at $(1,9)$ and the unsafe cell at $(5,7)$.
Task M sets the goal at $(1,1)$, with unsafe cells at $(5,7),(7,5)$ for Deterministic and Windy, and at the four teleport cells for Teleporting.
Arrival at the goal yields $+1$ and terminates; arrival at an unsafe cell yields $0$ and terminates; all other transitions yield $0$.
The uniform initial-state distribution excludes the goal and unsafe cells, leaving $66$ valid starts for task U, $65$ for local task M, and $63$ for teleporting task M.

For a stationary policy $\pi$, we evaluate its exact 200-step expected discounted return in the true kernel $P^\star$ starting from $W_0 = 0$:
\begin{equation}
W_{h+1}(s) = \sum_{s'} P^\star(s'\mid s,\pi(s))
\bigl[r(s') + 0.99(1-d(s'))W_h(s')\bigr].
\end{equation}
Averaging $W_{200}$ uniformly over nonterminal initial states gives $J_{200}(\pi)$, and we report the normalized return $R = J_{200}(\widehat{\pi}) / J_{200}(\pi_{\rm ref})$, where $\pi_{\rm ref}$ is the stationary policy planned using the true kernel $P^\star$.
For confirmation tasks U and M, the reference returns $J_{200}(\pi_{\rm ref})$ are $0.905685859$ and $0.707044247$ in Deterministic, $0.764032000$ and $0.634879448$ in Windy, and $0.938261698$ and $0.924447956$ in Teleporting.
Transition MSE is averaged over all $68\times4\times68$ tensor entries, including zeros outside $\Omega_x$.

Table~\ref{tab:expapp_v8_fourrooms_models} reports all nine confirmation model pairs and all $18$ individual task cells.
All six stochastic model pairs improve both mean return and transition MSE.
At the individual task level, $11$ of $12$ stochastic confirmation cells improve and one ties (Teleporting seed $5$, task U), while all deterministic cells achieve exact recovery and a normalized return of $1.000000$.

\begin{table*}[h]
\centering\small
\setlength{\tabcolsep}{5pt}
\caption{\textbf{Complete confirmation results in FourRooms (all 9 model pairs and 18 held-out task cells).}
Full-kernel transition MSE (P-MSE) is multiplied by $10^3$; task and mean returns are normalized by the true-kernel reference policy.}
\label{tab:expapp_v8_fourrooms_models}
\begin{tabular*}{\textwidth}{@{\extracolsep{\fill}}lcrrrrrrrr@{}}
\toprule
& & \multicolumn{2}{c}{P-MSE ($\times 10^{-3}$) $\downarrow$} & \multicolumn{2}{c}{Task U return $\uparrow$} & \multicolumn{2}{c}{Task M return $\uparrow$} & \multicolumn{2}{c}{Mean return $\uparrow$} \\
\cmidrule(lr){3-4}\cmidrule(lr){5-6}\cmidrule(lr){7-8}\cmidrule(l){9-10}
Dynamics & Seed & Anchor & Fusion & Anchor & Fusion & Anchor & Fusion & Anchor & Fusion \\
\midrule
Deterministic & 3 & 0.000000 & 0.000000 & 1.000000 & 1.000000 & 1.000000 & 1.000000 & 1.000000 & 1.000000 \\
Deterministic & 4 & 0.000000 & 0.000000 & 1.000000 & 1.000000 & 1.000000 & 1.000000 & 1.000000 & 1.000000 \\
Deterministic & 5 & 0.000000 & 0.000000 & 1.000000 & 1.000000 & 1.000000 & 1.000000 & 1.000000 & 1.000000 \\
\addlinespace
Windy & 3 & 5.486784 & \textbf{1.057961} & 0.648856 & \textbf{0.994828} & 0.607539 & \textbf{0.998446} & 0.628197 & \textbf{0.996637} \\
Windy & 4 & 5.704928 & \textbf{1.054456} & 0.430891 & \textbf{0.998759} & 0.616352 & \textbf{0.995849} & 0.523622 & \textbf{0.997304} \\
Windy & 5 & 5.711757 & \textbf{0.964104} & 0.674066 & \textbf{0.998043} & 0.608816 & \textbf{0.996030} & 0.641441 & \textbf{0.997036} \\
\addlinespace
Teleporting & 3 & 7.927170 & \textbf{0.213734} & 0.856468 & \textbf{0.999839} & 0.505480 & \textbf{1.000000} & 0.680974 & \textbf{0.999919} \\
Teleporting & 4 & 13.327192 & \textbf{0.788955} & 0.986576 & \textbf{0.999839} & 0.646657 & \textbf{1.000000} & 0.816617 & \textbf{0.999919} \\
Teleporting & 5 & 7.230360 & \textbf{0.928200} & 0.999839 & 0.999839 & 0.443523 & \textbf{1.000000} & 0.721681 & \textbf{0.999919} \\
\bottomrule
\end{tabular*}
\end{table*}

\subsection{Spatial diagnostics of recovered models}
\label{expapp:v10_spatial_diagnostics}

\begin{figure*}[h]
\centering
\begin{minipage}[h]{0.48\textwidth}
\centering
\includegraphics[width=\linewidth]{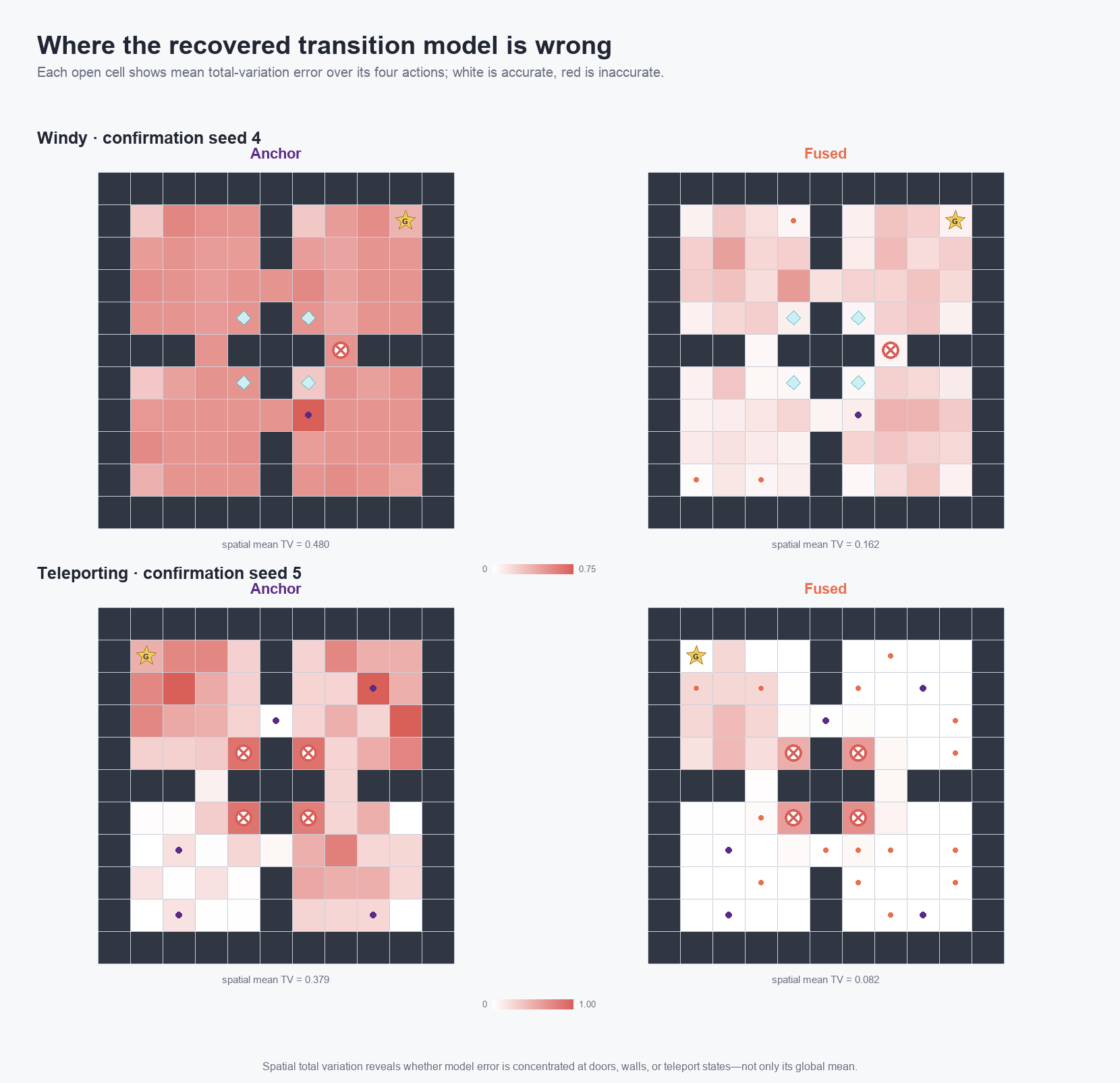}
\end{minipage}\hfill
\begin{minipage}[h]{0.48\textwidth}
\centering
\includegraphics[width=\linewidth]{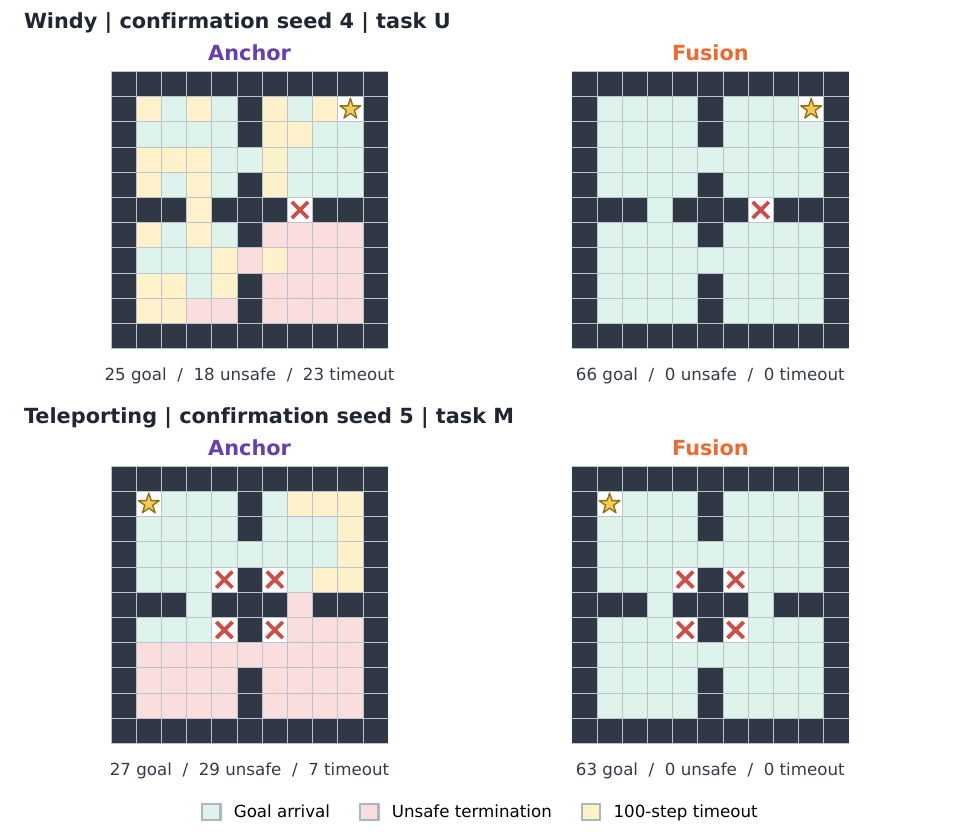}
\end{minipage}
\caption{\textbf{Spatial transition errors and all-start execution outcomes in FourRooms (Windy seed 4 / task U and Teleporting seed 5 / task M).}
\textbf{Left:} State-wise mean transition TV from Equation~\eqref{eq:expapp_v10_state_tv} (white indicates zero error; purple/orange dots mark source goals; star and red crosses mark the test goal and unsafe cells).
\textbf{Right:} Paired 100-step rollout outcomes across all nonterminal start states (green: goal arrival; red: unsafe termination; yellow: timeout).}
\label{fig:expapp_v10_spatial_error}
\vspace{-0.5cm}
\end{figure*}

To visualize where transition errors occur spatially, we examine Windy confirmation seed $4$ on task U and Teleporting confirmation seed $5$ on task M, matching the illustrative models in Figure~\ref{fig:exp_v11_fourrooms}.
For a recovered kernel $\widehat{P}$, define the state-wise action-averaged total variation (TV) error:
\begin{equation}
\label{eq:expapp_v10_state_tv}
e_{\rm TV}(s)=\frac{1}{4}\sum_{a\in\mathcal A}
\frac{1}{2}\sum_{s'\in\mathcal S}
\left|\widehat P(s'\mid s,a)-P^\star(s'\mid s,a)\right|.
\end{equation}
Figure~\ref{fig:expapp_v10_spatial_error} (left) colors every open state by $e_{\rm TV}(s)$, showing that fusing the supplemental banks reduces the spatial mean of $e_{\rm TV}(s)$ from $0.480$ to $0.162$ in Windy and from $0.379$ to $0.082$ in Teleporting.
When executing each planned policy once from every valid nonterminal initial state under shared start-specific random streams (seeded by $20260904+7919s$ for row-major state index $s$, up to $100$ steps; Figure~\ref{fig:expapp_v10_spatial_error}, right), Fusion reaches the goal from all $66$ Windy starts and all $63$ Teleporting starts, compared with $25$ and $27$ starts for Anchor.

Table~\ref{tab:expapp_v10_bank_growth_metrics} further evaluates models recovered from successive prefixes of the learned Q bank ($K=1,2,3,4$ for Windy and $K=5,10,15,20$ for Teleporting).
In Windy, normalized return increases monotonically from $0.4309$ to $0.9988$ as mean TV drops from $0.4798$ to $0.1621$.
Teleporting illustrates why downstream planning performance should be examined alongside average transition error: moving from $K=5$ to $K=10$ maps reduces mean TV from $0.3793$ to $0.1061$, yet normalized return dips from $0.4435$ to $0.3643$ before reaching $1.0000$ at $K=15$ and $K=20$, where the remaining transition ambiguities along the safe detour are resolved.

\section{Continuous-state realization and complete results}
\label{expapp:v8_continuous}

\subsection{Source banks, model fitting, and architectures}
\label{expapp:v8_continuous_fit}

\begin{table}[h]
\centering\small
\setlength{\tabcolsep}{4pt}
\caption{\textbf{Incremental prefix evaluation of fixed learned Q banks.}
Mean TV is averaged over all states and actions; normalized return uses the 200-step exact evaluation on the selected test task.}
\label{tab:expapp_v10_bank_growth_metrics}
\begin{tabular*}{\linewidth}{@{\extracolsep{\fill}}lrrr@{}}
\toprule
Dynamics & Q records & Mean TV $\downarrow$ & Normalized return $\uparrow$\\
\midrule
Windy & 1 & 0.4798 & 0.4309\\
 & 2 & 0.2068 & 0.9857\\
 & 3 & 0.1893 & 0.9982\\
 & 4 & \textbf{0.1621} & \textbf{0.9988}\\
\addlinespace
Teleporting & 5 & 0.3793 & 0.4435\\
 & 10 & 0.1061 & 0.3643\\
 & 15 & \textbf{0.0807} & \textbf{1.0000}\\
 & 20 & 0.0825 & \textbf{1.0000}\\
\bottomrule
\end{tabular*}
\end{table}

In each continuous-state environment, two specialist banks $L$ and $R$ are trained separately on disjoint pairs of the four source goals listed in Table~\ref{tab:exp_v8_continuous_source_goals}, while the single-agent baseline is trained on the union of all four goals.
Thus both the single-agent model and the two-bank model cover the exact same four source goals.
Each source agent is trained for $20$M environment steps using a goal-conditioned Q-network (four 1024-unit hidden layers in MountainCar and Pendulum; six 2048-unit hidden layers in Reacher, with layer normalization and sigmoid outputs), discount $\gamma = 0.99$, $256$ parallel environments, $64$ rollout steps per update, minibatch size $256$, and a linearly decaying learning rate starting at $10^{-4}$, then frozen prior to world-model recovery.

\begin{table}[!htbp]
\centering\small
\setlength{\tabcolsep}{4pt}
\caption{\textbf{Source goals for the continuous-state environments.}
The single-agent baseline is trained on the union of Banks $L$ and $R$. Source rewards are sparse arrival indicators with goal radii $0.1$, $0.25$, and $0.2$, respectively.}
\label{tab:exp_v8_continuous_source_goals}
\begin{tabular*}{\linewidth}{@{\extracolsep{\fill}}llll@{}}
\toprule
Environment & Coordinate & Bank $L$ & Bank $R$ \\
\midrule
MountainCar & Position & $-1.2,\;0$ & $-0.6,\;0.6$ \\
Pendulum & Angle & $-2.4,\;0.8$ & $-0.8,\;2.4$ \\
Reacher & Fingertip & $(1,0),\;(-1,0)$ & $(0,1),\;(0,-1)$ \\
\bottomrule
\end{tabular*}
\end{table}

At each world-model update, we sample a batch of states uniformly from the state domain, independent uniform discrete actions, and source goals from each bank.
Letting $\ell_b(\theta)$ denote the batch mean of absolute Bellman residuals for specialist bank $b \in \{L, R\}$, we minimize $\tfrac{1}{2}\ell_L(\theta) + \tfrac{1}{2}\ell_R(\theta)$, which corresponds to Equation~\eqref{eq:parametric_inversion} with equal task weights $w_i = 1/4$ across the four goals.
At the predicted next state $f_\theta(s,a)$, we evaluate the source arrival reward $r_i$, termination indicator $d_i$, and exact discrete-action maximum $\widehat{V}_i(f_\theta(s,a)) = \max_{a'}\widehat{Q}_i(f_\theta(s,a), a')$.
Only the world-model parameters $\theta$ are updated via Adam for $20{,}000$ steps (initial learning rate $10^{-4}$; batch size $4096$ with cosine decay in MountainCar and Pendulum; batch size $1024$ with linear decay in Reacher), backpropagating through the state inputs of the frozen Q-networks.
The dynamics model is a residual MLP $f_\theta(s,a) = s + h_\theta(s,a)$ with two 256-unit $\tanh$ hidden layers, one-hot action encoding, and output-layer initialization scale $0.01$.
In Reacher, four-dimensional joint-angle and velocity states are sampled and predicted directly, with fingertip $(x,y)$ coordinates computed via forward kinematics for source reward and Q-network evaluation.
Predicted angles are wrapped to $[-\pi, \pi]$ in Pendulum and Reacher.

\subsection{Downstream tasks, grid value iteration, and evaluation}
\label{expapp:v8_continuous_evaluation}

All three environments have continuous state spaces and discrete action sets: MountainCar uses three thrust actions; Pendulum uses torques $\{-2, 0, 2\}$; and our planar two-link Reacher applies torques $\{-1, 0, 1\}$ per joint ($9$ actions total) with unit-length links.
All downstream test tasks are sparse, first-arrival tasks that terminate upon first entry into the target region:
\begin{itemize}[nosep, leftmargin=*]
    \item \textbf{MountainCar:} \emph{Fast car} requires velocity $|v - 0.06| < 0.01$; \emph{Gentle car} requires position $|x - 0.6| < 0.1$ while terminating with zero reward whenever $|v| > 0.05$; \emph{Shortest path} requires reaching either $|x + 1| < 0.1$ or $|x - 0.4| < 0.1$.
    \item \textbf{Pendulum:} \emph{Upright} requires Euclidean distance $\sqrt{\theta^2 + \omega^2} < 0.35$ from $(0,0)$; \emph{Spin} requires $|\omega - 4| < 0.5$; \emph{Diagonal} requires Euclidean distance below $0.4$ from $(\theta, \omega) = (1.6, -1.5)$.
    \item \textbf{Reacher:} \emph{Fingertip} requires fingertip distance below $0.2$ from $(\sqrt{2}, \sqrt{2})$; \emph{Angle} requires joint-angle coordinate distance below $0.2$ from $(0, \pi)$; \emph{Velocity} requires angular-velocity distance below $0.2$ from $(2, 2)$.
\end{itemize}

\begin{table}[!htbp]
\centering\small
\setlength{\tabcolsep}{4pt}
\caption{\textbf{Numerical settings for continuous-state planning and evaluation} ($\gamma = 0.99$, initial-state seed $0$, source Q seed $25$).}
\label{tab:exp_v8_continuous_protocol}
\begin{tabular*}{\linewidth}{@{\extracolsep{\fill}}lrrr@{}}
\toprule
Setting & MountainCar & Pendulum & Reacher \\
\midrule
State dim.\ / Actions & $2$ / $3$ & $2$ / $3$ & $4$ / $9$ \\
VI grid points & $200^2$ & $101^2$ & $17^4$ \\
Max VI iterations & $10{,}000$ & $2000$ & $1000$ \\
VI stopping threshold & $10^{-10}$ & $10^{-7}$ & $10^{-6}$ \\
Starts $N$ / Horizon $H$ & $512$ / $200$ & $512$ / $200$ & $256$ / $100$ \\
World-model seeds & 10--12 & 10--12 & 13--15 \\
\bottomrule
\end{tabular*}
\end{table}

Table~\ref{tab:exp_v8_continuous_protocol} lists the value-iteration grid resolutions and evaluation horizons.
The planning grids span $[-1.2, 0.6]\times[-0.07, 0.07]$ for MountainCar, $[-\pi, \pi]\times[-8, 8]$ for Pendulum, and $[-\pi, \pi]^2\times[-2, 2]^2$ for Reacher.
For every recovered model and test task, value iteration evaluates continuation values at $f_{\widehat{\theta}}(s,a)$ via multilinear grid interpolation (clipping out-of-range coordinates to the grid boundary), and the resulting greedy policy is rolled out in the true simulator from the $N$ fixed initial states.
For model $m$ and task $t$, the normalized return divides the mean discounted simulator return $R_{m,t} = \frac{1}{N}\sum_{n=1}^N \sum_{k=0}^{H-1} 0.99^k r_t(s_{n,k+1})$ by the reference return $R_{\mathrm{grid},t}$ computed by running the same grid-based value iteration on the true simulator dynamics.

\subsection{Complete task-level results and replay statistics}
\label{expapp:v12_continuous_replays}

Table~\ref{tab:exp_v8_continuous_task_means} reports the task means across the three world-model seeds, and Table~\ref{tab:exp_v8_continuous_all_cells} lists all $27$ individual paired task cells.
In MountainCar, source Q-network training was initialized across seeds $24$--$26$, among which seed $25$ satisfied the pre-specified source-task competence threshold; all three environments therefore evaluate world-model fits conditional on the competent source Q constructor (seed $25$).

\begin{table}[!htbp]
\centering\small
\setlength{\tabcolsep}{3.5pt}
\caption{\textbf{Continuous-control downstream task means.}
Averaged over three world-model seeds per environment ($R_{\mathrm{grid}}$ is the absolute discounted return of the true-dynamics grid planner).}
\label{tab:exp_v8_continuous_task_means}
\begin{tabular*}{\linewidth}{@{\extracolsep{\fill}}llrrrr@{}}
\toprule
Env. & Task & $R_{\mathrm{grid}}$ & Single & Two-bank & Diff. \\
\midrule
MCar & Fast car & 0.4363 & 0.9593 & 0.9396 & -0.0197 \\
 & Gentle car & 0.3765 & 0.8838 & \textbf{0.9937} & +0.1099 \\
 & Shortest & 0.6253 & 0.9615 & \textbf{0.9961} & +0.0346 \\
\addlinespace
Pend. & Upright & 0.7893 & 0.9998 & \textbf{1.0010} & +0.0012 \\
 & Spin & 0.8875 & 0.9995 & \textbf{1.0000} & +0.0005 \\
 & Diagonal & 0.8078 & 1.0001 & \textbf{1.0002} & +0.0001 \\
\addlinespace
Reach. & Fingertip & 0.6906 & 1.0026 & 0.9995 & -0.0031 \\
 & Angle & 0.4551 & 1.0957 & \textbf{1.1735} & +0.0778 \\
 & Velocity & 0.6213 & 0.9440 & \textbf{0.9456} & +0.0016 \\
\bottomrule
\end{tabular*}
\end{table}

\paragraph{Illustrative cases and full-cohort replay outcomes.}
\label{expapp:v13_gain_examples}
To record full trajectories for Figure~\ref{fig:exp_v13_continuous_benefits}, we replayed the saved single-agent and two-bank models (WM seed $10$ for MountainCar \emph{Gentle car} and Pendulum \emph{Upright}, and WM seed $13$ for Reacher \emph{Angle}) across all fixed initial states ($512$, $512$, and $256$ starts).
Within each task's improvement class $\mathcal{C}$ (starts where only the two-bank policy reaches the goal in MountainCar and Reacher, or reaches it earlier in Pendulum), Figure~\ref{fig:exp_v13_continuous_benefits} displays the start nearest the class-median return difference $\Delta_n = R_{\mathrm{two},n} - R_{\mathrm{single},n}$:
start $57$ in MountainCar (hilltop arrival at step $102$ vs.\ timeout at step $200$; $5$ of $512$ starts belong to $\mathcal{C}$, turning $4$ timeouts and $1$ speed violation into arrivals);
start $116$ in Pendulum (arrival at step $23$ vs.\ step $24$; $100$ of $512$ starts arrive earlier, $393$ tie, and $19$ arrive later); and
start $80$ in Reacher (joint-angle arrival at step $59$ vs.\ timeout at step $100$; $16$ of $256$ starts belong to $\mathcal{C}$ vs.\ $11$ starts where only the single-agent policy arrives, accounting for the net increase from $203$ to $208$ goal arrivals).
Table~\ref{tab:exp_v13_paired_returns} summarizes the complete paired return outcomes across all initial states.

\begin{table}[h]
\centering\small
\setlength{\tabcolsep}{3.5pt}
\caption{\textbf{Simulator replay start-cohort outcomes.}
Wins ($\Delta_n > 10^{-6}$), ties ($|\Delta_n| \le 10^{-6}$), losses ($\Delta_n < -10^{-6}$), mean return difference $\Delta$, and total goal arrivals (Single / Two-bank).}
\label{tab:exp_v13_paired_returns}
\begin{tabular*}{\linewidth}{@{\extracolsep{\fill}}lrrrrr@{}}
\toprule
Env.\ (Starts) & Wins & Ties & Losses & Mean $\Delta$ & Goals (S/T) \\
\midrule
MCar (512) & 409 & 103 & 0 & +0.0338 & 507 / \textbf{512} \\
Pend.\ (512) & 100 & 393 & 19 & +0.0015 & 512 / \textbf{512} \\
Reach.\ (256) & 114 & 89 & 53 & +0.0144 & 203 / \textbf{208} \\
\bottomrule
\end{tabular*}
\end{table}

\section{Controlled acquisition-budget and Q-perturbation studies}
\label{expapp:v8_records}

Both controlled studies in Sections~\ref{sec:exp_v8_resources} and~\ref{sec:exp_v8_noise} use the Windy FourRooms kernel ($\gamma = 0.99$, local cardinal support $m_x \le 5$), fit each row on $\Delta_{m_x}$ via HiGHS dual simplex ($10^{-9}$ primal and dual tolerances, single-thread execution, cross-checked against interior-point solves), and evaluate planned policies over $H=200$ steps on confirmation tasks U and M.
Downstream value iteration initializes $V_0 = 0$, iterates until successive differences fall below $10^{-12}$ (cap $20{,}000$), accepts the final iterate, and recomputes one-step action backups before extracting the greedy policy.

Alongside full-kernel transition MSE ($E_P$) and normalized return, we record the mean absolute one-step backup prediction discrepancy across all state--action queries for the true optimal test values $\psi_j(s') = r_j(s') + \gamma(1-d_j(s'))V_j^\star(s')$:
\begin{equation}
\label{expapp:v8_backup}
E_{\rm backup}=\frac{1}{2|\mathcal S||\mathcal A|}
\sum_{j=1}^2\sum_{s,a}
\left|\sum_{s'}\bigl(\widehat P-P^\star\bigr)(s'\mid s,a)
\psi_j(s')\right|.
\end{equation}

\subsection{Acquisition-budget controls}
\label{expapp:v8_resources}

For each seed $z \in \{701,\dots,706\}$, four distinct source goals $\{g_1, g_2, g_3, g_4\}$ are drawn from the eligible open states of Windy FourRooms using \texttt{default\_rng(12000+seed)} (excluding the four corners and four doors).
At base checkpoint $T$, one bank of $K$ tasks performs $272T$ transition draws and $272KT$ scalar Q updates using learning rate $\alpha_t = \max\{0.01,\, 0.2 - 0.19t/19999\}$.
Anchor, supplemental, and pooled random streams use seeds $40000+10z$, $40000+10z+1$, and $40000+10z+2$, so the same-goal and new-goal supplemental banks share identical sampling randomness while remaining independent of the anchor bank.

\begin{table}[!htbp]
\centering\small
\setlength{\tabcolsep}{3.5pt}
\caption{\textbf{Acquisition budget accounting at base checkpoint $T=20{,}000$ sweeps} in Windy FourRooms.}
\label{expapp:v8_budget}
\begin{tabular*}{\linewidth}{@{\extracolsep{\fill}}lrrrr@{}}
\toprule
Condition & Records & Goals & Draws (M) & Updates (M)\\
\midrule
Anchor (Original) & 2 & 2 & 5.44 & 10.88\\
Same goals & 4 & 2 & 10.88 & 21.76\\
New goals & 4 & 4 & 10.88 & 21.76\\
Longer training & 2 & 2 & 10.88 & 21.76\\
Pooled (updates) & 4 & 4 & 5.44 & 21.76\\
Pooled (draws) & 4 & 4 & 10.88 & 43.52\\
\bottomrule
\end{tabular*}
\end{table}

\begin{figure}[h]
\centering
\begin{minipage}[h]{0.48\textwidth}
\centering
\includegraphics[width=\linewidth]{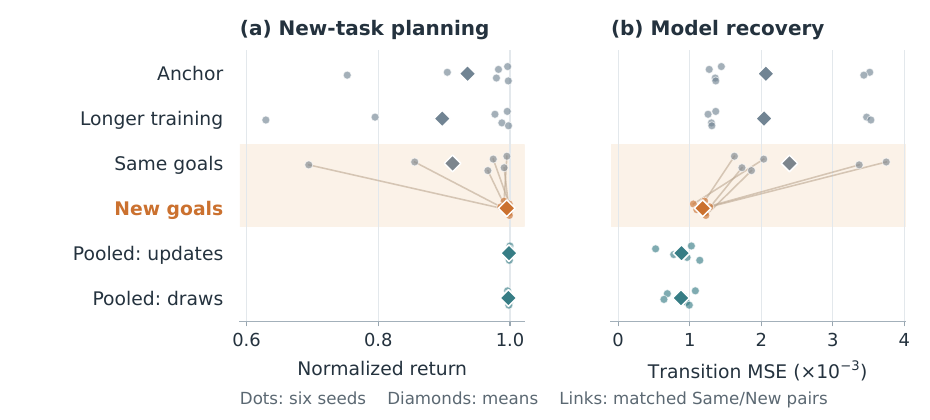}
\caption{\textbf{All six acquisition conditions at $T=20{,}000$.}
Dots show the six paired trials; diamonds show condition means.}
\label{fig:expapp_v8_all_controls}
\end{minipage}\hfill
\begin{minipage}[t]{0.48\textwidth}
\centering
\includegraphics[width=\linewidth]{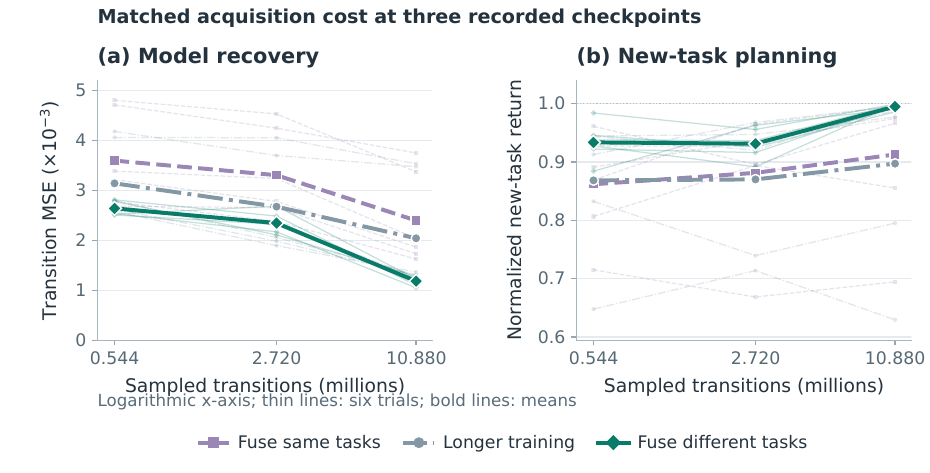}
\caption{\textbf{Scaling across acquisition budgets.}
Trajectories at $0.544$M, $2.720$M, and $10.880$M sampled transitions.}
\label{fig:exp_v9_budget_scaling}
\end{minipage}
\end{figure}

Table~\ref{expapp:v8_budget} summarizes the six conditions at $T=20{,}000$.
Figure~\ref{fig:expapp_v8_all_controls} compares all six conditions at $T=20{,}000$, and Figure~\ref{fig:exp_v9_budget_scaling} plots the scaling trajectories across $T \in \{1000, 5000, 20000\}$ ($0.544$M, $2.720$M, and $10.880$M transition draws).
Table~\ref{expapp:v8_resource_means} reports the six-seed means across all three checkpoints, and Table~\ref{expapp:v8_resource_pairs} lists all six paired seeds at $T=20{,}000$.

\begin{table}[h]
\centering\small
\setlength{\tabcolsep}{3.5pt}
\caption{\textbf{Acquisition-study means across six seeds at all three base checkpoints.}
MSE and one-step backup error ($E_{\rm backup}$) are multiplied by $10^3$.}
\label{expapp:v8_resource_means}
\begin{tabular*}{\linewidth}{@{\extracolsep{\fill}}rlrrr@{}}
\toprule
Base $T$ & Condition & Return $\uparrow$ & MSE $\downarrow$ & Backup $\downarrow$\\
\midrule
1,000 & Anchor & 0.8248 & 3.1984 & 8.5616 \\
 & Same goals & 0.8618 & 3.5936 & 9.0139 \\
 & New goals & \textbf{0.9336} & \textbf{2.6372} & \textbf{8.5670} \\
 & Longer training & 0.8684 & 3.1388 & 8.7821 \\
 & Pooled (updates) & 0.9170 & 2.1613 & 7.8144 \\
 & Pooled (draws) & 0.9293 & 2.3226 & 8.0930 \\
\addlinespace
5,000 & Anchor & 0.8843 & 3.0025 & 8.9468 \\
 & Same goals & 0.8813 & 3.3015 & 8.4026 \\
 & New goals & \textbf{0.9313} & \textbf{2.3437} & \textbf{7.3479} \\
 & Longer training & 0.8701 & 2.6723 & 8.1857 \\
 & Pooled (updates) & 0.9492 & 2.0094 & 7.4319 \\
 & Pooled (draws) & 0.9694 & 1.7673 & 6.0115 \\
\addlinespace
20,000 & Anchor & 0.9355 & 2.0639 & 4.3630 \\
 & Same goals & 0.9128 & 2.3946 & 5.1624 \\
 & New goals & \textbf{0.9950} & \textbf{1.1810} & \textbf{2.7408} \\
 & Longer training & 0.8971 & 2.0394 & 4.2371 \\
 & Pooled (updates) & 0.9984 & 0.8855 & 2.2336 \\
 & Pooled (draws) & 0.9976 & 0.8785 & 1.8879 \\
\bottomrule
\end{tabular*}
\end{table}

\begin{table}[!htbp]
\centering\small
\setlength{\tabcolsep}{3pt}
\caption{\textbf{Paired seed results for \emph{Same goals} (S) vs.\ \emph{New goals} (N) at $T=20{,}000$.}
MSE and Backup are multiplied by $10^3$.}
\label{expapp:v8_resource_pairs}
\begin{tabular*}{\linewidth}{@{\extracolsep{\fill}}crrrrrr@{}}
\toprule
Seed & \multicolumn{2}{c}{Return $\uparrow$} & \multicolumn{2}{c}{MSE $\downarrow$} & \multicolumn{2}{c}{Backup $\downarrow$}\\
\cmidrule(lr){2-3}\cmidrule(lr){4-5}\cmidrule(l){6-7}
& S & N & S & N & S & N\\
\midrule
701 & \textbf{0.9952} & 0.9909 & 1.6248 & \textbf{1.2078} & 4.0271 & \textbf{3.8200}\\
702 & 0.9745 & \textbf{0.9988} & 2.0341 & \textbf{1.0510} & 4.7156 & \textbf{2.4038}\\
703 & 0.8553 & \textbf{0.9860} & 3.7467 & \textbf{1.2799} & 8.5170 & \textbf{2.9194}\\
704 & 0.6945 & \textbf{0.9963} & 3.3685 & \textbf{1.0991} & 7.6447 & \textbf{2.5390}\\
705 & 0.9911 & \textbf{0.9989} & 1.7303 & \textbf{1.2230} & 3.4109 & \textbf{2.3006}\\
706 & 0.9663 & \textbf{0.9991} & 1.8631 & \textbf{1.2252} & 2.6593 & \textbf{2.4618}\\
\bottomrule
\end{tabular*}
\end{table}

\subsection{Controlled Q-value perturbations}
\label{expapp:v8_noise}

In the perturbation study (Section~\ref{sec:exp_v8_noise}), each realization $z \in \{601,\dots,606\}$ draws four independent uniform $[-1,1]$ reward fields over the $68$ states (seeded by $[z, 11]$) and normalizes each to unit supremum norm ($u, h_1, h_2, h_3$) with $d_i(s') = 0$.
The three four-task families are \emph{Repeated} ($u, u, u, u$), \emph{Near / Similar} ($u$ and $(u+0.05h_i)/\|u+0.05h_i\|_\infty$ for $i=1,2,3$), and \emph{Distinct / Different} ($u, h_1, h_2, h_3$).
After solving for the exact optimal Q tables $Q_i^\star$ to fixed-point tolerance $10^{-11}$ (followed by linear policy evaluation polishing, verifying optimal Bellman residuals below $2\times 10^{-11}$), we add independent Gaussian noise $\widehat{Q}_i(s,a) = Q_i^\star(s,a) + 100\sigma\,\Xi_i(s,a)$ with $\sigma \in \{0, 10^{-5}, 10^{-4}, 10^{-3}\}$ and $\Xi_i(s,a) \sim \mathcal{N}(0,1)$ (seeded by $[z, 29]$), yielding entrywise noise standard deviations $100\sigma \in \{0, 0.001, 0.01, 0.1\}$.
Both $\widehat{Q}_i(s,a)$ and $\widehat{V}_i(s') = \max_{a'}\widehat{Q}_i(s',a')$ are evaluated from the perturbed arrays.

% Figure~\ref{fig:expapp_v8_prediction} and Table~\ref{expapp:v8_noise_means} report the six-realization means across all $12$ conditions.
% Consistent with Proposition~\ref{prop:prediction_control}, \emph{Distinct} tasks maintain low one-step backup error ($0.002366$) and near-optimal planning return ($0.990092$) at the highest noise level ($100\sigma = 0.1$), whereas \emph{Near} tasks suffer severe error amplification ($E_{\rm backup} = 0.009611$, return $0.675355$).

% \begin{figure*}[t]
% \centering
% \includegraphics[width=0.84\textwidth]{figs/noise_prediction_diagnostic.pdf}
% \caption{\textbf{Planning return and one-step backup prediction error under two-sided Q-value noise.}
% Left: normalized return. Right: mean absolute one-step backup error $E_{\rm backup}$ from Equation~\eqref{expapp:v8_backup}.
% Thin lines show six realizations and bold lines show condition means.}
% \label{fig:expapp_v8_prediction}
% \end{figure*}

\begin{table}[!htbp]
\centering\small
\setlength{\tabcolsep}{3pt}
\caption{\textbf{Controlled Q-perturbation results averaged over six realizations in Windy FourRooms.}
Noise SD lists the entrywise standard deviation $100\sigma$.}
\label{expapp:v8_noise_means}
\begin{tabular*}{\linewidth}{@{\extracolsep{\fill}}lrrrr@{}}
\toprule
Family & Noise SD & MSE $\downarrow$ & Backup $\downarrow$ & Return $\uparrow$\\
\midrule
Repeated & 0 & 0.005551 & 0.011627 & 0.4920 \\
Repeated & 0.001 & 0.004973 & 0.011050 & 0.4623 \\
Repeated & 0.01 & 0.004993 & 0.011102 & 0.4733 \\
Repeated & 0.1 & 0.005110 & 0.011533 & 0.5206 \\
\addlinespace
Near & 0 & $3.3\!\times\!10^{-27}$ & $3.6\!\times\!10^{-15}$ & 1.0000 \\
Near & 0.001 & $6.4\!\times\!10^{-5}$ & 0.000608 & 0.9984 \\
Near & 0.01 & 0.001120 & 0.003825 & 0.9567 \\
Near & 0.1 & 0.004202 & 0.009611 & 0.6754 \\
\addlinespace
Distinct & 0 & $1.4\!\times\!10^{-29}$ & $1.3\!\times\!10^{-15}$ & \textbf{1.0000} \\
Distinct & 0.001 & $\mathbf{1.9\!\times\!10^{-6}}$ & $\mathbf{2.8\!\times\!10^{-5}}$ & \textbf{1.0000} \\
Distinct & 0.01 & $\mathbf{2.3\!\times\!10^{-5}}$ & $\mathbf{0.000269}$ & \textbf{0.9998} \\
Distinct & 0.1 & $\mathbf{0.000564}$ & $\mathbf{0.002366}$ & \textbf{0.9901} \\
\bottomrule
\end{tabular*}
\end{table}

\paragraph{Geometry and solver verification.}
For a candidate support of size $m$, let $U \in \mathbb{R}^{m\times(m-1)}$ have orthonormal columns spanning $\mathbf{1}^\perp$.
Evaluating the singular spectrum of $\widehat{\Phi}U/\sqrt{4}$ shows that independent entrywise noise can make the \emph{Repeated} family's perturbed matrices numerically full rank (under tolerances $10^{-10}$ and $10^{-9}$) while their recovered predictions remain poor, confirming that noisy numerical rank alone does not establish informative task constraints.
In the LP solves, subtracting each row's first candidate column entry from both the measurement row and target value preserves simplex residuals identically since $\mathbf{1}^\top p = 1$.
Across all $72$ fits ($19{,}584$ primary dual-simplex solves and $1{,}152$ interior-point cross-checks), the maximum probability mass error was $2.19\times10^{-11}$, the minimum probability entry was $-8.73\times10^{-12}$, the maximum primal--dual gap was $2.98\times10^{-9}$, and the maximum cross-solver objective difference was $2.18\times10^{-10}$, confirming that the observed differences reflect intrinsic sensitivity to Q-value errors rather than solver inaccuracy.